\documentclass[11pt,letterpaper]{article}
\usepackage[margin=1in]{geometry}
\usepackage{lmodern}
\usepackage[T1]{fontenc}
\usepackage{microtype,graphicx,booktabs,amsmath,amssymb,amsthm,mathtools}
\PassOptionsToPackage{hyphens}{url}
\usepackage{tikz}
\usepackage{algorithm,algorithmic}
\usepackage[round,authoryear]{natbib}
\usepackage[hidelinks]{hyperref}

\usepackage{tabularx,array,multirow,placeins}
\newcommand{\R}{\mathbb R}
\DeclareMathOperator{\Cov}{Cov}

\DeclareMathOperator{\rank}{rank}

\DeclareMathOperator{\col}{col}

\DeclareMathOperator{\ch}{ch}

\newtheorem{theorem}{Theorem}

\newtheorem{corollary}[theorem]{Corollary}
\theoremstyle{definition}

\newtheorem{example}{Example}
\theoremstyle{remark}

\title{IV-CRL: Instrumental-Variable Causal Representation Learning with Correlated Disturbances}
\author{Yang Ni\\
  \small Department of Statistics and Data Science\\
  \small The University of Texas at Austin\\
  \small\texttt{yang.ni@austin.utexas.edu}}
\date{}
\hypersetup{pdftitle={IV-CRL: Instrumental-Variable Causal Representation Learning with Correlated Disturbances},pdfauthor={Yang Ni},
  pdfkeywords={causal representation learning, instrumental variables, latent confounding, sparse measurement models}}
\begin{document}
\maketitle

\begin{abstract}
We study how instrumental variables (IVs) identify a causal graph from linear mixtures of latent variables. Each IV directly affects one unknown latent variable, and every latent variable has at least one IV. Proportional effects across measurements identify IVs that share a target. If every mixture of two or more loading columns has more nonzero entries than each contributing column, sparsity identifies the loadings and acyclicity matches them to their targets. The graph is identifiable even under unmeasured confounding. We establish graph selection consistency under additional conditions. With probability tending to one, our estimator, IV-CRL, ranks every true edge above every absent edge and recovers the exact directed graph by thresholding. In simulations calibrated to gene expression data, this ordering often survived modest departures from exact sparsity. In Gaussian chain simulations, IV-CRL recovered the correct skeleton more often than FOFC/MIMBuild and RLCD, which used measurements alone. In a separate benchmark, IV-CRL recovered the directed graph more often than TMLearn when the latent disturbances were correlated.
\end{abstract}
\section{Introduction}
Does working-memory capacity affect reading comprehension? Suppose we observe readers' genotypes and task scores. When readers answer a question after a passage disappears, working memory may help them recall a detail, understand the passage, or both. A common cause may also make the two abilities vary together.

In this example, we treat genotypes as instrumental variables (IVs) and assume that each variant directly affects one of the two abilities. More generally, each IV has one unknown latent target, and each latent variable has at least one IV. IVs with the same target have proportional effects across measurements, even when their effects on the target differ in magnitude or sign. We can therefore group IVs by target and identify each target's total effects on the measurements up to scale. To recover the graph, we ask how many direct loadings are needed to explain those total effects. Under our sparsity condition, the true latent DAG is the unique graph, up to relabeling, that explains them with the fewest nonzero direct loadings.

We make three contributions.
\begin{itemize}\setlength\itemsep{1pt}
\item We establish conditions under which the IV effects on the measurements identify the latent directed graph up to relabeling, even with correlated disturbances. Building on the minimum-support basis criterion of \citet{gottlieb2010matrix}, we characterize when the sparsest loading basis is unique and show how acyclicity uniquely matches its directions to the IV targets.
\item We propose an estimator that groups IVs by their estimated effects across measurements and finds loadings in the span of those effect vectors. We establish when its edge ranking is consistent and bound its coefficient error under departures from exact sparsity.
\item We compare IV-CRL with observational methods across IV strengths and under independent and correlated disturbances. Using graphs with known edges and loadings calibrated to a real gene expression dataset, we also examine when a reliable ranking translates into a correct graph.
\end{itemize}

\begin{figure}[t]
\centering
\includegraphics[width=.96\textwidth]{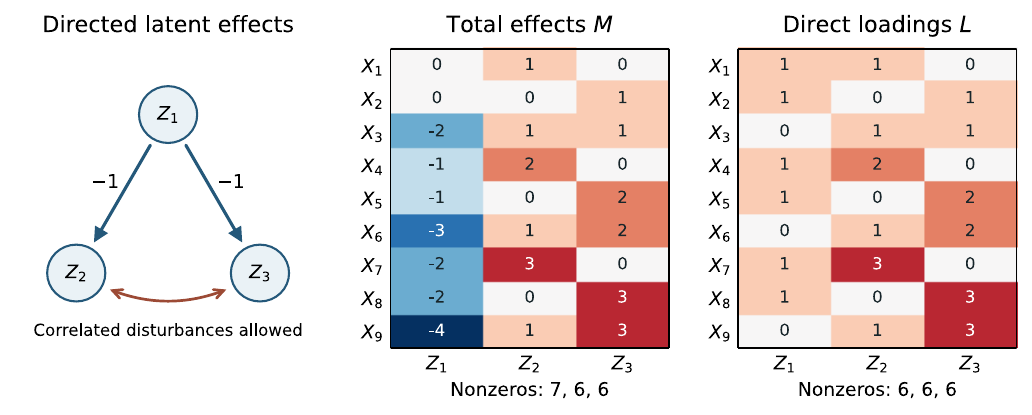}
\caption{A decomposition with overlapping loading supports. Every measurement cross-loads on two latent variables, and each loading column has six nonzeros. With $B_{21}=B_{31}=-1$, the first total-effect column is $m_1=\ell_1-\ell_2-\ell_3$ and has seven nonzeros. The IVs identify the direction of each total-effect column. Loading sparsity distinguishes the direct effects. The bidirected link denotes permitted disturbance dependence.}
\label{fig:identification}
\end{figure}
\subsection{Related work}
Our sparse-basis estimator builds on the coordinate-anchored $\ell_1$ programs of \citet{anandkumar2013learning}. Their TMLearn algorithm estimates the column space of the loading matrix from observational data. In its repeated-view setting, independent skewed innovations allow higher moments across views to identify latent directions \citep[Section~4]{anandkumar2012extended}. ER-SpUD uses the same single-column programs after transposition and selects sparse, linearly independent candidates \citep{spielman2012exact}. We apply the anchored programs to the column space estimated from IV effects, and then cluster candidate directions to select loadings. Earlier IV methods with unknown targets observe the causal variables themselves \citep{li2023unspecified,chen2024discovery}, whereas here each measurement can depend on several latent variables.

Interventional CRL compares measurement distributions across environments \citep{squires2023linear,varici2025score}. Soft interventions can identify the graph even when the latent coordinates remain ambiguous \citep{zhang2023identifiability,varici2025score,jin2024general}. Related work exploits sparse mechanism changes \citep{lachapelle2026partial} or extrapolates intervention effects \citep{saengkyongam2024rep4ex}. For linear latent equations with unrestricted linear mixing, however, pure mean shifts leave the graph unidentified because a change in the mixing matrix can conceal a change in the graph \citep[Appendix~D, Fact~2]{buchholz2023learning}. In our model, each IV produces just such an additive shift. Joint regression on the observed IVs identifies the total-effect directions. Our restriction on loading supports then distinguishes direct measurement effects from effects transmitted through descendants, identifying the latent DAG even with correlated disturbances.

\section{From IV effects on measurements to the latent graph}
\label{sec:model}
For each subject we observe IVs $W\in\R^K$ and measurements $X\in\R^p$ of latent variables $Z\in\R^d$. Our structural and measurement equations are
\begin{equation}
 Z=BZ+\Gamma W+\varepsilon,\qquad X=LZ+e .
 \label{eq:model}
\end{equation}
The coefficient $B_{kj}$ gives the effect of latent variable $j$ on its child $k$ in a directed acyclic graph (DAG). Column $\ell_j$ of $L$ gives the direct effect of latent variable $j$ on each measurement.

\begin{example}[Working memory and reading comprehension]\label{ex:two-latents}
Can genotypes and task scores reveal whether working memory causally affects reading comprehension despite unmeasured confounding? If working memory ($Z_1$) affects comprehension ($Z_2$) by $b$, its total effect on $X_i$ is $m_{i1}=L_{i1}+bL_{i2}$, the sum of its direct effect and its effect through comprehension.
\begingroup
\setlength{\abovedisplayskip}{3pt}\setlength{\belowdisplayskip}{3pt}
\setlength{\abovedisplayshortskip}{3pt}\setlength{\belowdisplayshortskip}{3pt}
\[
\begin{tikzpicture}[>=stealth,baseline=(z1.base),
  common cause/.style={font=\footnotesize,inner sep=1pt},
  confounding/.style={->,densely dashed}]
\node (z1) at (-1.45,0) {$Z_1$};
\node (z2) at (1.45,0) {$Z_2$};
\node[font=\footnotesize] at (-1.85,1.22) {Working memory ($Z_1$)};
\node[font=\footnotesize] at (2.02,1.22) {Reading comprehension ($Z_2$)};
\node (w1) at (-2.62,.72) {$W_1$};
\node (w2) at (-1.16,.72) {$W_2$};
\node (w3) at (2.16,.72) {$W_3$};
\draw[->] (w1) -- (z1.north west);
\draw[->] (w2) -- (z1.north);
\draw[->] (w3) -- (z2.north);
\node at (-3.35,-1.12) {$\cdots$};
\node (xm) at (-2.55,-1.12) {$X_{i-1}$};
\node[label={[font=\footnotesize,yshift=-6pt]below:Passage-question score}] (xi) at (0,-1.12) {$X_i$};
\node (xp) at (2.55,-1.12) {$X_{i+1}$};
\node at (3.35,-1.12) {$\cdots$};
\node[common cause] (uzz) at (0,.91) {$U_{ZZ}$};
\node[common cause] (uzx) at (-3.26,-.51) {$U_{ZX}$};
\node[common cause] (uxx) at (2.55,-1.98) {$U_{XX}$};
\draw[confounding] (uzz) to[out=-105,in=20] (z1);
\draw[confounding] (uzz) to[out=-75,in=160] (z2);
\draw[confounding] (uzx) -- (z1);
\draw[confounding] (uzx) -- (xm);
\draw[confounding] (uxx.west) to[out=140,in=-8] (xi.east);
\draw[confounding] (uxx.north) -- (xp.south);
\draw[->] (z1) -- node[above] {$b$} (z2);
\draw[->] (z1) -- (xm);
\draw[->] (z1) -- node[midway,below left,inner sep=1pt] {$L_{i1}$} (xi);
\draw[->] (z2) -- node[midway,below right,inner sep=1pt] {$L_{i2}$} (xi);
\draw[->] (z2) -- (xp);
\end{tikzpicture}
\]\endgroup
Dashed arrows denote unmeasured common causes. Only $X_i$ loads on both abilities among the three scores shown. Across measurements, $m_1=\ell_1+b\ell_2$ and $m_2=\ell_2$.
\end{example}

Let $t(k)$ denote the unknown target of IV $W_k$. We impose the following conditions.
\begin{description}\setlength{\itemsep}{0pt}
\item[(R) Relevance.] Each $W_k$ has a non-zero effect on its target, i.e., $\Gamma_{t(k),k}\ne 0$.
\item[(E) Exclusion restriction.] Each $W_k$ affects the measurements only through $Z_{t(k)}$. It enters no other latent equation ($\Gamma_{jk}=0$ for $j\ne t(k)$) and has no direct effect on any measurement.
\item[(U) Unconfoundedness.] The IVs are uncorrelated with disturbances $\Cov(W,\varepsilon)=\Cov(W,e)=0$. The latent and measurement disturbances may be correlated within and across equations, so the latent variables and measurement can still be confounded.
\item[(C) Coverage.] Every latent variable is the direct target of at least one IV, so every row of $\Gamma$ is nonzero.
\item[(E$'$) Exclusion of exact linear dependence.] The loading matrix $L$ has full column rank, and $\Cov(W)$ is nonsingular.
\end{description}
Conditions (R), (E), and (U) are the standard IV assumptions \citep{hernan2006instruments}. For full graph identification, IV methods commonly add coverage (C) \citep{li2023unspecified,sarkar2026bayesian}. The analogous requirement in single-target soft-intervention CRL is that every latent variable be targeted in at least one environment \citep{zhang2023identifiability}. 

Let $T=(I-B)^{-1}$, which collects the effects along directed paths. 
Column $m_j$ of $M=LT$ gives the total effects of $Z_j$ on the measurements. Substituting for $Z$ in \eqref{eq:model} gives the joint regression coefficient:
\begin{equation}
 \Theta=\Cov(X,W)\Cov(W)^{-1}=M\Gamma.
 \label{eq:reduced}
\end{equation}
A unit increase in IV $W_k$, holding the other IVs fixed, shifts its target $Z_{t(k)}$ by $\Gamma_{t(k),k}$. The $k$th column of $\Theta$, $\Theta_{:k}=\Gamma_{t(k),k}m_{t(k)}$, therefore gives the total effects of $W_k$ on the measurements. Since $L$ has full column rank by (E$'$) and $T$ is invertible by acyclicity, $M=LT$ also has full column rank and hence its columns are linearly independent. Consequently, two IVs have proportional total effects on the measurements exactly when they share a target. Under (C), every $m_j$ appears up to scale, so $\col(\Theta)=\col(M)=\col(L)$. Thus $\rank(\Theta)$ identifies $d$, which we take as given in estimation.

These total-effect directions still leave the arrows in $B$ undetermined. In Example~\ref{ex:two-latents}, working memory has total effects $m_1=\ell_1+b m_2$. The same $m_1$ permits no arrow if $\ell_1=m_1$, or any coefficient $b'$ if $\ell_1=m_1-b'm_2$. More generally, any acyclic coefficient matrix $H$ reproduces $M$ with loadings $M(I-H)$. \citet[Appendix~D, Fact~2]{buchholz2023learning} exhibit the corresponding ambiguity for pure shift interventions. To distinguish the direct loadings, we impose the following condition, where $\|\cdot\|_0$ counts nonzero entries.
\begin{description}\setlength{\itemsep}{0pt}
\item[\hypertarget{cond:S}{(S) Support separation.}] Every linear combination of at least two loading columns has more nonzero entries than each contributing column. That is, $\|Lv\|_0>\max_{j:v_j\ne 0}\|\ell_j\|_0$ for every $v\in\R^d$ with $\|v\|_0\ge 2$.
\end{description}
Condition~\hyperlink{cond:S}{(S)} allows cross-loadings. Two loading columns have overlapping supports precisely when some measurement has a nonzero direct loading on both latent variables. The corresponding non-strict inequality characterizes minimum total support \citep[Lemma~5]{gottlieb2010matrix}. Strictness rules out a tie obtained by replacing a participating column with a mixture. The loading-support expansion and genericity conditions of \citet{anandkumar2013learning} imply (S).

We refer to \textbf{R}elevance,  \textbf{E}xclusion,  \textbf{S}upport separation,  \textbf{C}overage,  \textbf{U}nconfoundedness, and  \textbf{E}xclusion of exact linear dependence collectively as the RESCUE conditions, under which we establish model identifiability.
\begin{theorem}[Identification]\label{thm:id}
For full-rank $L$, condition~\hyperlink{cond:S}{(S)} is equivalent to uniqueness of the minimum-total-support basis of $\col(L)$ up to permutation and nonzero column scaling. Under model~\eqref{eq:model} and the RESCUE conditions, form $M$ by choosing one nonzero vector on each distinct line spanned by a column of $\Theta$. In these units,
\[
 B=\underset{H\in\mathcal D_d}{\operatorname{unique\,argmin}}\,
 \|M(I-H)\|_0,\qquad L=M(I-B),
\]
where $\mathcal D_d$ contains the acyclic zero-diagonal matrices, and $\Gamma=M^\dagger\Theta$.
\end{theorem}
Theorem~\ref{thm:id} separates two questions. First, which directions in the column space of the observable IV coefficient matrix $\Theta$ are direct loadings? In any competing basis, we can match each column to a different original loading that contributes to it. Under (S), every mixture increases the count relative to its match. Conversely, a mixture violating (S) can replace its most widely supported contributor without increasing the count. This proves the equivalence for bases.

Second, which loading belongs to which latent variable? Once the loadings are known up to scale and order, their coordinates in the basis given by the columns of $M$ must form $I-B$ after matching and rescaling. Because each diagonal entry of $I-B$ is one, every matched column must have a nonzero entry in its assigned diagonal position. A second such matching would require a directed cycle, which acyclicity rules out. The graph is thus identified under (S), with coefficients expressed in the latent units set by the chosen columns of $M$.

Figure~\ref{fig:identification} illustrates (S) when each measurement loads on exactly two latent variables. Each loading column has six nonzeros, but combining two columns gives at least eight and combining all three gives at least seven. Thus (S) distinguishes the three loading columns even though no measurement loads on just one latent variable.

If a known subset of single-target IVs covers every latent variable, the remaining IVs may directly affect several latent variables. The targets of the single-target IVs can be unknown. Appendix~\ref{app:mixed-ivs} gives the identification argument. Learning which IVs are single-target when this subset is unknown remains an open problem for this model.

When all IVs are single-target but coverage is incomplete, the IV responses still identify the total-effect directions of the covered latent variables, and $\rank(\Theta)$ equals their number. Even a direct edge between two covered variables can remain unidentified if an uncovered variable mediates the effect (Appendix~\ref{app:partial-coverage}).

\section{Estimation}\label{sec:alg}
Building on identification, Algorithm~\ref{alg:primary} estimates the latent graph. In step~\ref{step:regression}, we estimate $\Theta$ by jointly regressing the measurements $X$ on the centered IVs $W$. The leading $d$ left singular vectors of $\widehat\Theta$ form $\widehat Q$, an estimated orthonormal basis for $\col(\Theta)=\col(M)=\col(L)$. We use this basis in two ways. In Section \ref{sec:ivtt}, we group IVs by the columns of $A=\widehat Q^\top\widehat\Theta$, the projected IV effects on the measurements. IVs with the same target have proportional effects, so each group yields one total-effect direction in $M$. In Section \ref{sec:etl}, we search $\col(\widehat Q)$ for sparse vectors to estimate the direct loadings in $L$ independently of the IV groups. Appendix~\ref{app:est-implementation} gives implementation details for each step.

\begin{algorithm}[t]
\caption{IV-CRL for measurements with unknown IV targets}\label{alg:primary}
\begin{algorithmic}[1]
\REQUIRE Paired observations $(W_i,X_i)_{i=1}^n$, dimension $d$, and $\tau=n^{-1/4}$.
\STATE\label{step:regression} Estimate $\widehat\Theta$, its leading left singular vectors $\widehat Q$, and projected IV effects $A=\widehat Q^\top\widehat\Theta$.
\STATE\label{step:group} Group the columns of $A$ by single linkage and refine the partition using \eqref{eq:repair}.
\STATE\label{step:screen} Screen ambiguous IVs and estimate one total-effect direction per group to form $\widehat M$.
\STATE\label{step:anchors} Solve \eqref{eq:lp} for each eligible measurement and normalize the candidate loading vectors.
\STATE\label{step:cluster} Cluster the candidate loading vectors into $d$ groups by direction, up to sign.
\STATE\label{step:polish} Refine each group's minimum-$\ell_1$ member using its near-zero entries to form $\widehat L$.
\STATE\label{step:match} Match and rescale the columns of $\widehat M^\dagger\widehat L$ to estimate $I-B$ and then refit the coefficients to obtain $\widehat B$.
\STATE\label{step:dag} Rank directed pairs by $|\widehat B_{kj}|$ and threshold the ranking to obtain a DAG.
\ENSURE IV assignments, signed coefficients $\widehat B$, ranked edges, and a DAG, or the stage at which the fit failed.
\end{algorithmic}
\end{algorithm}

\subsection{Estimating IV targets and total-effect directions}\label{sec:ivtt}
IVs with the same target have proportional total effects, even when they act in opposite directions. Step~\ref{step:group} first groups the columns of $A$ by single linkage, treating opposite directions as equivalent. Single linkage can join two targets through a chain of short links. To refine the initial $d$ groups, we fit one line through the origin to all the IVs in each group. Writing $y_k$ for the projected effect of IV $k$ weighted for estimation precision, we score a partition $\mathcal G$ by
\begin{equation}
 J(\mathcal G)=\sum_{G\in\mathcal G}
 \min_{\|u\|_2=1,\,(a_k)_{k\in G}}
 \sum_{k\in G}\|y_k-a_k u\|_2^2 .
 \label{eq:repair}
\end{equation}
Each IV has its own signed strength $a_k$ along the group's direction $u$. Each group therefore contributes the sum of squared perpendicular distances to its line. We refine the partition by accepting local changes that reduce $J$.

If working memory acts mainly through comprehension in Example~\ref{ex:two-latents}, then $b\ell_2$ dominates $\ell_1$. The two total-effect lines are close, so variants targeting different abilities can be hard to distinguish. Step~\ref{step:screen} therefore removes an IV if moving it to at least one other group increases $J$ by at most one estimated noise unit. We map the fitted line for each group's retained IVs back to measurement space to estimate a column of $\widehat M$. We scale each column to length $\sqrt p$ and give its largest absolute entry a positive sign.

\subsection{Estimating the loadings}\label{sec:etl}
We now turn from total effects to direct loadings. Motivated by condition~\hyperlink{cond:S}{(S)}, we seek sparse vectors in $\col(\widehat Q)$ by minimizing their $\ell_1$ norm. To exclude the zero vector as a trivial minimizer, we fix one entry to one, without loss of generality. With measurement $i$ as the anchor, step~\ref{step:anchors} solves
\begin{equation}
 \min_{v\in\R^d}\|\widehat Qv\|_1
 \quad\text{subject to }(\widehat Qv)_i=1 .
 \label{eq:lp}
\end{equation}
Every loading direction admits an anchor. We skip nearly vanishing rows of $\widehat Q$ for stability. Anchors can yield duplicate lines or favor mixtures with smaller $\ell_1$ norm. Step~\ref{step:cluster} selects $d$ unit candidates as initial cluster centers, called \emph{seeds}, and groups candidates by direction up to sign.

A cluster center can inherit nonzero entries from candidates that mix several loadings. To estimate where the direct loading vanishes, step~\ref{step:polish} uses the near-zero entries of the unit candidate with smallest $\ell_1$ norm in each cluster. We then choose the unit vector in $\col(\widehat Q)$ with the least squared loading on those measurements (Appendix~\ref{app:est-implementation}). The $d$ refined columns, scaled to length $\sqrt p$, form $\widehat L$ in loading-cluster order. We next match them to the IV groups.

\subsection{Estimating the latent causal graph}
Since $L=M(I-B)$, step~\ref{step:match} expresses the estimated loadings in the total-effect basis as $C_0=\widehat M^\dagger\widehat L$. At population, acyclicity gives a unique matching with nonzero diagonal entries (Theorem~\ref{thm:id}). In the sample, we assign loading column $\widehat\pi(j)$ to IV group $j$ and divide that column by its signed diagonal entry, since $(I-B)_{jj}=1$. This gives
\[
\begin{aligned}
 \widehat\pi &\in \arg\max_{\pi}\prod_{j=1}^d |(C_0)_{j,\pi(j)}|,\\
 (B_{\rm raw})_{kj}
 &= \mathbf{1}\{k=j\}
 -\frac{(C_0)_{k,\widehat\pi(j)}}{(C_0)_{j,\widehat\pi(j)}} .
\end{aligned}
\]
Because $B_{\rm raw}$ uses estimated loading directions, its implied direct effects $\widehat M(I-B_{\rm raw})$ can be small but nonzero where the true loading vanishes. Therefore, we perform a refit that uses the equations implied by these zeros. In Example~\ref{ex:two-latents}, suppose working memory affects scores on tasks with the passage visible only through comprehension. Then $L_{i1}=0$ implies $m_{i1}=b m_{i2}$, so we estimate $b$ as a slope through the origin across those tasks. In general, the nonzeros in column $j$ of $B_{\rm raw}$ select candidate children. We refit their coefficients by least squares on the estimated zero-loading rows for latent variable $j$. This gives $\widehat B$, with the preliminary coefficients retained if the regression lacks full rank. Appendix~\ref{app:est-implementation} gives the row selection rule and regression.

Step~\ref{step:dag} ranks edges by $|\widehat B_{kj}|$ in the units set by $\widehat M$. For a DAG, we retain edges above $\tau=n^{-1/4}$ in magnitude, raising the cutoff only as needed for acyclicity (see Theorem~\ref{thm:est} for a theoretical justification).

\section{When does the estimator recover the graph?}\label{sec:theory}
Theorem~\ref{thm:id} identifies the latent graph from population IV effects. Does Algorithm~\ref{alg:primary} recover it as the sample grows? Even with population moments, a true loading direction can escape every anchored $\ell_1$ program. The following \emph{population certificate} gives sufficient conditions for each true direction to appear among the candidates, survive clustering, and remain distinguishable under small perturbations of the moments. 

\paragraph{A population certificate.}
Let $t_j=\ell_j/\|\ell_j\|_2$ and $q_i=Q^\top e_i$ for an orthonormal basis $Q$ of $\col(L)$. The checks are invariant to the choice of basis and the signs of the loading directions.

\emph{Anchored optima.} For each $q_i\ne0$, the certificate requires an $x=Qv$ with $x_i=1$ and a witness $z$. With $Z=\{k:x_k=0\}$ and $S=Z^c$, they satisfy
\begin{align}
 Q_Z^\top z&=\|x\|_1 q_i-Q_S^\top\operatorname{sign}(x_S),\nonumber\\[-2pt]
 \|z\|_\infty&<1,\qquad
 \rank\!\begin{pmatrix}Q_Z\\q_i^\top\end{pmatrix}=d .
 \label{eq:dual}
\end{align}
Indeed, any feasible move $Qh$ satisfies $q_i^\top h=0$ and increases the objective by at least $(1-\|z\|_\infty)\|Q_Zh\|_1$. By the rank condition, this increase is at least $c_i\|h\|_2$ for some $c_i>0$. Thus $x$ is the unique minimizer, and the margin controls how far it moves when $\col(\widehat Q)$ replaces $\col(L)$. The unit candidates $u=x/\|x\|_2$ must include every $t_j$ up to sign. We retain repeated candidates from different anchors.

\emph{Selection and clustering.} We assume that each candidate outside the true loading lines lies in the span of true loading directions with strictly smaller $\ell_1$ norm. By the time selection reaches that candidate, the earlier seeds already span it. Thus only a new true direction can add a seed.

For clustering, we assume each candidate has a unique closest true line by absolute cosine. For the candidates $G_j$ closest to line $j$, we assume $F_j=\sum_{u\in G_j}uu^\top$ has a positive leading eigengap. Its leading unit eigenvector defines the updated center $c_j$ up to sign. We assume each $u\in G_j$ remains strictly closest to $c_j$ by absolute cosine. Within $G_j$, $t_j$ has smaller $\ell_1$ norm than every candidate off its line, so even tied minimizers select the same loading direction.

\emph{Refining loadings and estimating edge coefficients.} Refinement selects rows $I(t_j)=\{i:|(t_j)_i|\le .1\|t_j\|_\infty\}$. We assume that $t_j$ vanishes on these rows and its entry magnitudes avoid the cutoff by a positive margin. We also assume that $Q_{I(t_j)}$ has rank $d-1$ with smallest positive singular value above $10^{-8}$. Its one-dimensional null space therefore determines the line spanned by $t_j$.

Acyclicity and the full column ranks of $M$ and $L$ then give a unique diagonal matching. On the zero rows $Z_j$ of normalized loading $j$, we assume that $M_{Z_j,-j}$ has full column rank, so the coefficient refit is unique. After normalization, matched relative pivots, nonzero edge magnitudes, and nonzero loading magnitudes exceed their respective tolerances in step~\ref{step:match} (Appendix~\ref{app:est-implementation}). All strict inequalities hold with positive margins.

To pass from the population certificate to sample estimates, Theorem~\ref{thm:est} takes $d,p,K$ fixed with $d\ge2$ and assumes i.i.d.\ observations with finite fourth moments, a positive definite projected residual covariance, and a positive minimum distance between the lines spanned by the columns of $M$.

\begin{theorem}[Estimation and graph recovery]\label{thm:est}
Assume model~\eqref{eq:model}, (R), (E), (U), (C), (E$'$), and the population certificate above. Assume each eligible program~\eqref{eq:lp} is solved exactly or returns a feasible point with objective gap $O_p(n^{-1/2})$ (Appendix~\ref{app:est-implementation}, step~\ref{step:anchors}). After aligning labels and signs, Algorithm~\ref{alg:primary} estimates the unit loading directions and normalized edge coefficients with $O_p(n^{-1/2})$ error. With probability tending to one, it correctly groups and retains all IVs, ranks every true edge above every absent edge, and recovers the DAG by retaining exactly the pairs with $|\widehat B_{kj}|>\tau=n^{-1/4}$.
\end{theorem}

Two separation arguments explain recovery. First, the estimated effects of IVs sharing a target approach the same line, so single linkage recovers the true groups. Their population residual is zero, while a wrong assignment mixes distinct lines. Refinement and screening therefore preserve the groups with probability tending to one.

Second, when a candidate duplicates an earlier seed at population, sampling error gives their trial matrix a smallest singular value of order $O_p(n^{-1/2})$. The $n^{-1/4}$ cutoff therefore rejects the duplicate and admits a new loading direction with probability tending to one. The cluster and row margins preserve the subsequent choices, and full rank controls the final regression. If every coefficient estimate is within half the magnitude of the weakest true edge coefficient of its true value, then every true edge ranks above every absent edge. This guarantee assumes that the solver reaches the required accuracy. 

\paragraph{Certificate is sufficient but is it necessary?}
In 15 simulated designs without pure measurements, the estimator recovered all 15 loading bases from population moments, although seven designs failed the cosine-margin check after the cluster centers were updated. Appendix~\ref{app:synthetic-results} describes the designs and reports finite-sample graph recovery. These examples show that population recovery can succeed when this margin condition fails. Whether the estimator remains consistent without it is open. Condition (S) alone can yield a spurious edge even at population (Appendix~\ref{app:small}).

\subsection{Approximate sparsity}
Theorem~\ref{thm:est} bounds sampling error under exact sparsity. How much bias can the refit introduce when a loading it treats as zero is small but nonzero in the population? To separate this bias from sampling error, we write $L=L_0+E$ for a certified sparse $L_0$, holding $B$, $\Gamma$, and the IV and joint disturbance covariances fixed. We bound both contributions by using $r=\epsilon+s$, where $\epsilon=\|E\|_{\max}$ and $s$ bounds the operator-norm errors of the sample reduced form, normalized IV Gram matrix, and residual covariance about their perturbed population values.

Whether the same anchors and seeds are selected depends on the weakest anchor $a=\min_{q_i\ne0}\sqrt{p/d}\|q_i\|_2$ and the smallest loading-basis singular value $k=\sigma_{\min}([t_1,\ldots,t_d])$. Subspace perturbation and \eqref{eq:dual} bound the scaled row-norm errors by $C_a r$ and the unit candidate errors by $v=C_u r$, with reference-dependent constants. The anchor and seed cutoffs $g_a$ and $g_s$ (both $\tau$ by default) preserve these selections when
\begin{align}
 C_ar&<g_a<a-C_ar,\nonumber\\
 \sqrt d\,v&<g_s<k-\sqrt d\,v .
 \label{eq:guard}
\end{align}
The lower bounds keep noise from creating an anchor or an independent seed. The upper bounds let genuine anchors and loadings pass. Appendix~\ref{app:guard-order} gives the corresponding margins for grouping, row selection, matching, and refitting. All four intermediate-leakage donor designs in Section~\ref{sec:exp} violate the seed bound even at population.

\begin{corollary}[Local leakage]\label{cor:leak}
Under these margins, the maximum coefficient error, in the latent units set by normalizing the perturbed columns of $M$ and after alignment, is at most $Cr$ for a reference-dependent constant $C$. Every edge larger than $2Cr$ in magnitude ranks above every null pair. A strict cutoff $t\ge Cr$ excludes all null pairs and retains every edge larger than $t+Cr$. Its graph is acyclic.
\end{corollary}
As the sample grows, $s=O_p(n^{-1/2})$ vanishes, leaving $C\epsilon$ in the bound for fixed off-support loadings.

\begin{figure}[!htbp]\centering
\includegraphics[width=.78\linewidth]{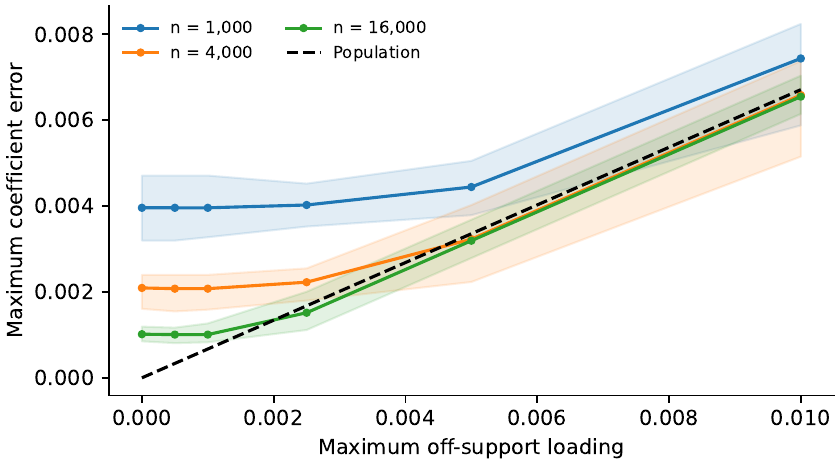}
\caption{Maximum normalized coefficient error by off-support loading magnitude. Solid curves and bands show medians and interquartile ranges over 24 independent paths. The dashed curve shows population error. Each path uses nested samples and shares draws across perturbations.}\label{fig:verified-leakage}
\end{figure}
Can the coefficient error actually persist within the certified neighborhood? In Figure~\ref{fig:verified-leakage}, we added small loadings on two rows where a latent variable originally had no direct effect. With exact zeros, the error fell as the sample grew. With nonzero loadings, the refit attributed part of their effect to an absent arrow, and the error approached a nonzero limit proportional to $\epsilon$ to first order. Appendix~\ref{app:certified-family} derives this limit.
\section{Experiments}\label{sec:exp}
We evaluate recovery at three stages. First, a correct partition groups IVs by target, up to labels. Second, we report average precision (AP), which weights precision at each score cutoff by the fraction of all true edges newly recovered at that cutoff. Unless stated otherwise, we pool directed pairs across datasets, so relative coefficient scales matter. Abstentions cost recall because every scheduled true edge enters its denominator. Third, an exact graph has the correct directed edges and, for IV-CRL, the correct partition before screening. The twenty-node ablation uses nested samples.

\subsection{IV-CRL ablations and comparators}
On 15 twenty-node graphs, we tested how three changes to IV-CRL affected recovery: omitting loading polish, using the cluster average, or omitting IV partition repair. On the same graphs, we evaluated IV-CRL against three comparators: \texttt{Greedy $\ell_1$}, \texttt{Greedy support count}, and \texttt{Independent LAD} (Table~\ref{tab:sweep}). IV-CRL and the three comparators used the same estimated IV groups. Each latent variable has two IVs and ten direct loadings among 200 measurements, with independent Gaussian disturbances. All 15 designs passed the loading certificate and the support-expansion check for (S) (Appendix~\ref{app:ablate}).

\begin{table}[!htbp]\centering\small
\caption{Pooled AP (exact DAGs out of 15). Without loading polish, each cluster contributes its minimum-$\ell_1$ member directly. Cluster average uses its fitted line instead. Without partition repair, IV grouping retains the single-linkage partition before screening.}\label{tab:sweep}
\setlength{\tabcolsep}{3pt}
\begin{tabular}{@{}lrrr@{}}\toprule
 &\multicolumn{3}{c}{Sample size}\\
Method &1,000&4,000&16,000\\\midrule
IV-CRL &.983 (4)&1.000 (14)&1.000 (15)\\
\addlinespace
\multicolumn{4}{@{}l}{\textit{IV-CRL ablations}}\\
Without loading polish &.988 (2)&1.000 (15)&1.000 (15)\\
Cluster average &.988 (0)&.997 (4)&.992 (1)\\
Without partition repair &.614 (3)&1.000 (14)&1.000 (15)\\
\addlinespace
\multicolumn{4}{@{}l}{\textit{Comparators}}\\
\texttt{Greedy $\ell_1$} &.831 (0)&1.000 (14)&1.000 (15)\\
\texttt{Greedy support count} &.266 (0)&.625 (0)&.833 (1)\\
\texttt{Independent LAD} &.976 (2)&.992 (9)&.974 (9)\\\bottomrule
\end{tabular}
\end{table}

The two greedy methods use the same unit loading candidates $u$ as IV-CRL. \texttt{Greedy $\ell_1$} orders them by increasing $\|u\|_1$, and \texttt{Greedy support count} orders them by the number of entries satisfying $\sqrt p\,|u_i|>\tau$. Each keeps a candidate if adding it leaves the smallest singular value above $\tau$, stopping at $d$ columns. These columns go directly to the matching step, bypassing clustering and loading refinement.

\texttt{Independent LAD} fits a separate least absolute deviations regression for each column of $\widehat M$. For each latent variable $j$, it chooses $b$ to minimize $\|\widehat m_j-\widehat M_{:,-j}b\|_1$. Since $L=M(I-B)$, the residual estimates the direct loading column and the slopes estimate outgoing edge coefficients. The regressions are fit separately across $j$, so they can produce a cycle. All three comparators use the same coefficient refit and DAG cutoff as IV-CRL. Appendix Table~\ref{tab:ablation-graph-metrics} reports mean structural Hamming distance (SHD), recall, and false discovery proportion (FDP) for the selected DAGs. Figure~\ref{fig:pr} gives the precision--recall curves.

Loading selection mattered most at $n=1{,}000$. IV-CRL, \texttt{Greedy $\ell_1$}, and \texttt{Greedy support count} returned 15, 14, and eight rankings, respectively. On the 14 shared fits, IV-CRL and \texttt{Greedy $\ell_1$} achieved pooled AP of .983 and .895. At larger sizes their exact graph counts agreed. The cluster average illustrates the gap between ranking and graph recovery. At $n=16{,}000$, it achieved AP .992 but recovered only one graph exactly. Halving the edge cutoff multiplier left rankings unchanged but reduced exact recovery at that size from 15 graphs to seven (Appendix~\ref{app:sens}).

Loading refinement reduced mean loading RMSE by 2--4\% across sample sizes, with no clear gain in graph recovery. Partition repair mattered most at $n=1{,}000$, where omitting it left three fits with unresolved targets and reduced pooled AP to .614. Weighting and screening left exact graph counts unchanged on this panel. With strong edges at $d=20$, however, weighted repair recovered ten of twelve partitions and unweighted repair recovered none. Appendix~\ref{app:ablate} gives additional ablations and grouping results.

\subsection{What changes with correlated disturbances?}

To examine the role of disturbance independence, we compared IV-CRL with TMLearn \citep[Section~4]{anandkumar2012extended} on matched four-node graphs. Each subject provides three measurement views of the same latent variables, with independent measurement noise and disjoint loading supports within each view. TMLearn uses second moments across views to estimate the loading space and third moments to recover total-effect directions under independent, skewed disturbances. It uses the known view correspondence, while IV-CRL learns total-effect directions from the IVs. We use the same normalization, matching, and graph cutoff for both methods.

We first used independent, skewed disturbances so both methods apply. We next added a common gamma component, inducing pairwise correlation .5 while preserving the disturbance marginals. The graphs, loadings, IVs, and measurement errors were shared across arms.

\begin{table}[!htbp]\centering\small
\caption{Four-node benchmark on 20 matched graphs. Each entry gives pooled AP (exact DAGs out of 20). Correlated structural disturbances have pairwise correlation .5.}\label{tab:tml}
\begin{tabular}{@{}llrr@{}}\toprule
Disturbances & Estimator & $n=1{,}000$ & $n=4{,}000$\\\midrule
Independent & IV-CRL & 1.000 (20) & 1.000 (20)\\
 & TMLearn & .964 (16) & 1.000 (20)\\
Correlated & IV-CRL & 1.000 (20) & 1.000 (20)\\
 & TMLearn & .330 (0) & .257 (0)\\\bottomrule
\end{tabular}\end{table}

Both methods recovered all twenty graphs at the larger sample size under independence (Table~\ref{tab:tml}). With correlated disturbances, IV-CRL again recovered every graph and TMLearn recovered none at either size. The shared disturbance changes the higher moments TMLearn uses to separate latent directions. It drops out of the IV cross moment because it is uncorrelated with the IVs.

\subsection{How much do IVs help recover the latent graph?}
We compared IV-CRL with two observational methods, \texttt{RLCD} \citep{dong2024versatile} and \texttt{FOFC/MIMBuild} \citep{kummerfeld2016causal}. All three methods used the same simulated measurements from a three-node Gaussian chain with four pure indicators per node. IV-CRL also observed two IVs per node. We varied IV strength while preserving the standardized population distribution of the measurements. We reused 100 replicate seeds across both IV strengths and sample sizes, yielding 400 datasets. Neither \texttt{RLCD} nor \texttt{FOFC/MIMBuild} can identify the chain's edge directions from measurements alone, even at the population level. The forward chain, reverse chain, and fork are observationally equivalent, so we scored all three methods on the undirected skeleton.

\begin{table}[!ht]\centering\small
\caption{Exact latent skeletons recovered per 100 datasets.}\label{tab:chain-main}
\setlength{\tabcolsep}{3pt}
\begin{tabular}{@{}rlrrr@{}}\toprule
$n$ & IV strength & IV-CRL & FOFC/MIMBuild & RLCD\\\midrule
500 & Weak (.3) & 64 & 62 & 0\\
500 & Strong (.7) & 99 & 63 & 0\\
1,000 & Weak (.3) & 89 & 70 & 15\\
1,000 & Strong (.7) & 100 & 65 & 15\\\bottomrule
\end{tabular}
\end{table}

At $n=500$, IV-CRL and FOFC/MIMBuild recovered similar numbers of skeletons with weak IVs, while IV-CRL recovered 99 of 100 with strong IVs (Table~\ref{tab:chain-main}). On the 93 common fits with weak IVs at this sample size, IV-CRL had higher mean recall than FOFC/MIMBuild (90.3\% versus 74.7\%) and higher mean FDP (8.2\% versus zero). Across all 400 datasets, IV-CRL recovered the exact skeleton 352 times and recovered both the directed graph and the IV partition 346 times. Appendix Table~\ref{tab:chain-benchmark} reports mean skeleton SHD, recall, and FDP on common fits in all four settings, alongside the number of graphs each method returned.

\subsection{How sparse must the loadings be?}
\begin{table}[!ht]\centering\small
\caption{Donor-calibrated recovery on 12 planted graphs and three samples per graph. Exact counts are out of 36. AP pools all attempts. Leakage is the fraction of the loading Frobenius norm outside the imposed support.}\label{tab:ranked-donor}
\setlength{\tabcolsep}{3pt}
\begin{tabular}{@{}lrrrr@{}}\toprule
Panel ($d$)& CD4 (4)& B (4)& Mono.\ (4)& CD4 (8)\\\midrule
\multicolumn{5}{@{}l}{Exactly sparse}\\
Exact, $n=480$ &29&31&29&4\\
Exact, $n=1{,}920$ &36&35&35&28\\[2pt]
\multicolumn{5}{@{}l}{Intermediate leakage, $n=1{,}920$}\\
Leakage &12.3\%&11.1\%&12.4\%&17.7\%\\
AP &.998&.995&.999&.978\\
Exact &22&24&30&11\\[2pt]
\multicolumn{5}{@{}l}{High leakage, $n=1{,}920$}\\
Leakage &44.3\%&40.8\%&44.8\%&58.3\%\\
AP &.466&.237&.276&.110\\
Exact &0&2&0&0\\\bottomrule
\end{tabular}
\end{table}

How sensitive is graph recovery to small loadings outside the assumed support? We calibrated the measurement model using OneK1K donor expression \citep{yazar2022single} and simulated IVs and latent graphs so the true edges were known. We used four latent variables in CD4 T cells, B cells, and monocytes, and eight in a second CD4 panel.

In one donor split, we regressed each eligible gene's expression jointly on one proxy gene per latent variable (e.g., TCF7, IL7R, LTB, and CCR7 in CD4). We selected four measurement genes per proxy and two per proxy pair with large absolute coefficients on the assigned proxies. These assignments defined the reference support. All designs retained the fitted loadings on that support. Outside it, we multiplied each fitted loading by 0 (exactly sparse), .25 (intermediate leakage), or 1 (high leakage).

For each synthetic subject, we drew genotype IVs independently of a donor sampled with replacement from the second split. The donor's centered proxy values and gene regression residuals supplied the paired disturbances $(\varepsilon,e)$ in \eqref{eq:model}. We generated three samples per planted DAG and fit IV-CRL to $(W,X)$. Each panel used 12 DAGs, with the same graphs, IVs, and disturbances across loading designs (Appendix~\ref{app:donor}).

With exactly sparse loadings at $n=1{,}920$, IV-CRL recovered 35--36 of 36 graphs in each four-node panel (Table~\ref{tab:ranked-donor}). In the eight-node CD4 panel, exact recovery rose from 4/36 at $n=480$ to 28/36 at $n=1{,}920$. Greedy $\ell_1$ recovered 4/36 and 27/36, respectively.

At intermediate leakage and $n=1{,}920$, pooled AP ranged from .978 to .999, yet 57 of 144 default graphs failed. In every four-node CD4 fit, all true edges ranked above all null edges, but the default cutoff recovered only 22 of 36 graphs. A .25 coefficient floor chosen on that panel gained 15 intermediate graphs across the other panels but lost five exactly sparse graphs. At high leakage (40.8--58.3\% off-support by Frobenius norm), AP fell to .110--.466, and only two of 144 graphs were exact, even with correct IV groups.

\section{Limitations}
Full graph identification extends to multi-target IVs when a known subset of single-target IVs covers every latent variable (Appendix~\ref{app:mixed-ivs}). Learning which IVs belong to such a subset remains open. Under partial coverage by single-target IVs, the total-effect directions of covered variables are identifiable, but even a direct edge between two covered variables can remain ambiguous (Appendix~\ref{app:partial-coverage}). Consistent estimation further requires a known dimension and sufficient separation among the total-effect directions and among candidate loading directions. The ranking guarantee is for fixed dimension and a specified normalization. At finite sample sizes, the estimator can abstain, and departures from sparsity can affect both the magnitudes and ordering of coefficients.

The donor experiments use planted graphs and four loading designs from one cohort. They therefore do not validate a real-world graph or establish how often real-world loadings satisfy the certificate.

\FloatBarrier
\bibliographystyle{plainnat}
\bibliography{references}

\clearpage
\appendix
\section{Proof of Theorem~\ref{thm:id}}
Substituting the structural equation in the measurement equation gives $X=M\Gamma W+M\varepsilon+e$. The cross-covariances of both disturbances with $W$ vanish. Hence $\Theta=M\Gamma$, independently of the joint disturbance covariance. IV coverage makes every row of $\Gamma$ nonzero. Since each IV has a single target, these rows have disjoint supports and hence $\rank(\Gamma)=d$. Each nonzero column of $\Theta$ is proportional to the column of $M$ corresponding to its target; distinct columns cannot be proportional because $M$ has rank $d$. For any choice of representatives of these lines, relabel and rescale the latent coordinates accordingly. In those units $\Gamma=M^\dagger\Theta$. It remains to show how support separates the direct effects.

\begin{proof}
We first compare $L$ with every other basis of its column space. Such a basis has the form $LC$ for an invertible matrix $C=(c_1,\ldots,c_d)$. A nonzero term in the determinant of $C$ supplies a permutation $\pi$ such that $C_{\pi(j),j}\ne0$ for every $j$. This permutation matches each candidate basis column to a distinct original loading column that participates in it.

If $c_j$ has only one nonzero entry, then $Lc_j$ is a rescaled copy of $\ell_{\pi(j)}$ and has the same support size. If $c_j$ has at least two nonzero entries, condition~\hyperlink{cond:S}{(S)} gives $\|Lc_j\|_0>\|\ell_{\pi(j)}\|_0$. Summing over the matched columns yields $\|LC\|_0\ge\|L\|_0$. Equality is possible only when $C$ has one nonzero entry in every row and column, that is, when it represents a column permutation and rescaling.

For the converse, suppose separation fails for a mixed vector $v$. Among its participating columns, choose $j$ with largest support. Replacing column $j$ of the identity by $v/v_j$ produces an invertible matrix $C$ for which $\|LC\|_0\le\|L\|_0$. This matrix contains a mixed column. Since $L$ has full column rank, $LC$ cannot be a scaled permutation of $L$. Thus uniqueness of the sparsest basis fails.

We next restrict the comparison to bases arising from DAG decompositions. For an acyclic candidate $H$, the implied loading matrix is $M(I-H)=LC$, where $C=(I-B)^{-1}(I-H)$ is invertible. The first part of the proof shows that a support minimizer must have columns $c_j=a_je_{\pi(j)}$ for some permutation $\pi$ and nonzero scalars $a_j$. The unit diagonal of $(I-B)C=I-H$ then implies $1=a_j(I-B)_{j,\pi(j)}$. Any nontrivial permutation cycle would require a directed cycle in $B$, contradicting acyclicity. Hence $\pi$ is the identity, every $a_j=1$, and $H=B$. The formulae for $L$ and $\Gamma$ follow from the structural and moment identities. No step uses the covariance matrices of the disturbances.
\end{proof}

\subsection{Identification with a known subset of single-target IVs}\label{app:mixed-ivs}
Let $\mathcal I$ be a known set of IV indices. For each $k\in\mathcal I$, assume that $\Gamma_{:k}$ has exactly one nonzero entry, and that every latent variable is the target of at least one IV in $\mathcal I$. The target labels within $\mathcal I$ are unknown. For $k\notin\mathcal I$, allow $\Gamma_{:k}$ to have arbitrary support. All IVs satisfy (U) and affect the measurements only through the latent variables. Retain acyclicity, (E$'$), and (S).

Form $\Theta$ by jointly regressing $X$ on all IVs as in~\eqref{eq:reduced}, so that the coefficients account for correlations between IVs inside and outside $\mathcal I$. For $k\in\mathcal I$, the column $\Theta_{:k}=\Gamma_{t(k),k}m_{t(k)}$ identifies the line spanned by $m_{t(k)}$. Since $M$ has full column rank and $\mathcal I$ covers every target, grouping the columns indexed by $\mathcal I$ by proportionality gives exactly $d$ groups, one per target. Choosing one representative from each line identifies $M$ up to permutation and nonzero column scaling. In those coordinates, Theorem~\ref{thm:id} identifies $B$ and $L$ from $M$, and $\Gamma_{:k}=M^\dagger\Theta_{:k}$ identifies the direct effects of every IV, including the target set of a multi-target IV.

\subsection{Identification under partial IV coverage}\label{app:partial-coverage}
Retain single targeting, relevance, exogeneity, and the rank conditions, and let $C=\{t(k):1\le k\le K\}$ denote the set of covered latent variables. Each column of $\Theta$ is a nonzero multiple of $m_j$ for some $j\in C$, and each such $m_j$ occurs up to scale. Because the columns of $M$ are linearly independent, grouping proportional columns of $\Theta$ identifies the IV groups and the directions $\{m_j:j\in C\}$ up to relabeling and scaling. In particular,
\[
  \col(\Theta)=\operatorname{span}\{m_j:j\in C\},\qquad \rank(\Theta)=|C|.
\]
If $d$ is known independently, $\rank(\Theta)<d$ therefore detects incomplete coverage at population. With $d$ unknown, this rank gives the number of covered nodes and only a lower bound on $d$.

To see why the graph induced by $C$ can remain unidentified even under (S), consider three latent variables. Take two independent IVs $W_1,W_2$ with positive variances, independent of the disturbances. Let $a,b\ne0$ and set
\[
 Z_1=W_1+\varepsilon_1,\qquad Z_2=aZ_1+\varepsilon_2,\qquad
 Z_3=bZ_2+W_2+\varepsilon_3.
\]
The covered nodes are 1 and 3. In this chain the effect of $Z_1$ on $Z_3$ runs entirely through the uncovered node 2. In a second model keep the first two equations and replace the third by
\[
 Z_3=abZ_1+W_2+\widetilde\varepsilon_3,\qquad
 \widetilde\varepsilon_3=b\varepsilon_2+\varepsilon_3.
\]
The transformed disturbance remains independent of the IVs, and the model permits its correlation with $\varepsilon_2$. Substituting for $Z_2$ shows that the two models give identical $Z$ for every realization. With the same measurement equation $X=LZ+e$ and any full-rank $L$ satisfying (S), they thus have the same joint law of $(W,X)$. Both identify the same two total-effect directions, yet only the second graph contains the direct edge $1\to3$.

\section{Proof of Theorem~\ref{thm:est}}

\begin{proof}
\emph{IV grouping and estimation of $M$.} We first show that the grouping, refinement, and screen preserve the correct IV assignments. In fixed dimension OLS and the residual covariance have root-$n$ error. The gap between the $d$th singular value of $\Theta$ and zero gives $\|\widehat Q-Q\|_2=O_p(n^{-1/2})$ after an orthogonal change of coordinates. Within-target line distances vanish while between-target distances stay separated, so single linkage cut at $d$ groups recovers truth. 

Dividing the weighted objective by $n$ gives a limit that is zero at truth. Every other partition into $d$ nonempty groups mixes distinct lines in some group and has strictly positive cost. There are finitely many assignments. Thus no improving repair move leaves truth with probability tending to one. 

To see why the screen retains the correct assignments, consider transferring one IV. Any such transfer, including one that empties its source group, mixes two lines at its destination. Its loss grows as a positive constant times $n$, whereas the denominator in the screen is $O_p(\sqrt n)$ since the finite correlation matrix has bounded norm and the columns of $Y$ are $O_p(\sqrt n)$. Every IV survives. The separated leading singular value of each population group gives a root-$n$ estimate of its normalized line after lifting and undoing the whitening.

\emph{Anchored directions.} We next show that every eligible anchor returns a direction close to its population optimum. Nonzero anchor rows eventually pass eligibility and zero rows have estimated norm $O_p(n^{-1/2})$, below its order-$n^{-1/4}$ guard. For a nonzero anchor, rescaling a population feasible optimizer by its perturbed anchor value restores feasibility and changes its objective by $O_p(n^{-1/2})$. Let $\delta_{i,n}$ be the gap between the computed feasible objective and the sample minimum at anchor $i$. The rescaled population optimizer is a bounded competitor, so the computed objective is at most its objective plus $\delta_{i,n}$, and the computed coefficient vector is bounded in probability since $\widehat Q$ is an isometry. Rescaling back to the population anchor gives a feasible point with objective gap $O_p(n^{-1/2})+\delta_{i,n}$. By \eqref{eq:dual}, this bounds its distance to the population optimum up to a constant. Thus $\delta_{i,n}=O_p(n^{-1/2})$ preserves the root-$n$ direction rate. Exact solves have zero gap. A fixed numerical tolerance alone does not establish this asymptotic bound.

\emph{Seed selection.} Align each estimated unit candidate with its population line, and let $e_n$ be the largest Euclidean error over the finite anchor pool. The preceding argument gives $e_n=O_p(n^{-1/2})$. Each unit $\ell_1$ cost changes by at most $\sqrt p\,e_n$. With probability tending to one, every strict comparison of distinct population costs is therefore preserved. Candidates tied at population may occur in any order within their cost level.

Induct over these cost levels. Before the first level the selected set is empty. Suppose all true lines of smaller cost have one representative each and no other line has been admitted. For a noncopy at the current level, the certificate puts its population direction in the span of strictly cheaper true lines. For a repeated copy, its population line is already represented. In either case the matrix formed by appending the population direction has smallest singular value zero. Before $d$ seeds have been selected, the corresponding trial matrix has at most $d$ columns and operator-norm error at most $\sqrt d\,e_n$. Its smallest singular value is therefore at most $\sqrt d\,e_n<\tau$ with probability tending to one. The guard rejects it. 

It remains to check the first copy of an unrepresented true line. In this case, the reference trial consists of distinct columns of $[t_1,\ldots,t_d]$. Its smallest singular value is at least $k=\sigma_{\min}([t_1,\ldots,t_d])>0$, so the estimated trial clears $\tau$ on the same event for large $n$. Each true line has a certified anchor. These arguments hold in every order within a tied level, completing the induction. The procedure reaches $d$ seeds, one for each true line, without invoking the fallback.

\emph{Cluster assignments and the fixed point.} Relabel the seeds by the true lines they represent. An absolute cosine between a seed and a candidate changes by at most the sum of their direction errors. The minimum population gap between the winning and next cosine is positive over the finite pool, so the first assignments equal $G_1,\ldots,G_d$ simultaneously with probability tending to one. 

Given these assignments, the update uses exactly the population cluster memberships, including repeated anchors. Each unit outer product changes in operator norm by at most $2e_n$, hence $\|\widehat F_j-F_j\|_{\rm op}\le 2|G_j|e_n$. The positive leading eigengap bounds the error of the updated center by $O_p(e_n)$ up to sign. The certificate imposes a second strict cosine gap at these updated population centers. Applying the same comparison there leaves every candidate in its original cluster. Recomputing centers from these same sample members gives the same lines, which proves termination at a fixed partition. The within-cluster cost margin then excludes every noncopy from the minimum. Any tie among copies gives the same reference loading line and $O_p(n^{-1/2})$ direction error. The strict relative-mask margin fixes the selected rows with probability tending to one.

Write $v_j$ for the unit null vector of $Q_{I,:}$ on such a screen $I$, and $\widehat v_j$ for the sample minimizing vector. Its optimality gives $\|Q_{I,:}\widehat v_j\|_2\le 2\|\widehat Q_{I,:}-Q_{I,:}\|_2$. Hence its sine angle to $v_j$ is at most the latter bound divided by $\sigma_{d-1}(Q_{I,:})$. The pure-screen assumption puts the true loading on this null line. Lifting through $\widehat Q$ gives the claimed rate and full basis rank eventually clears the guard.

At truth the conversion matrix is a scaled and permuted $I-B$. A second perfect matching on its nonzero pattern would give a directed cycle. Thus the matched nonzero pivots are stable (with the stated numerical margins). Taking the pseudoinverse of $\widehat M$ and normalizing the matched pivots preserve the root-$n$ rate. The first refit's estimated zero rows equal $Z_j$ with probability tending to one because $n^{-1/4}$ dominates coefficient and direction error. The candidate children contain every true child. On these rows $m_j$ equals its linear combination of the true children's columns in the matched normalization. Every design from a subset of the other columns inherits full rank, so least squares has root-$n$ error, including the coefficients of extra children. The finite noise floor retains every true edge and excludes every null edge with probability tending to one. Its strict superlevel graph is then already acyclic, so the combined cutoff gives exactly this graph.
\end{proof}

\section{Proof of Corollary~\ref{cor:leak}}\label{app:guard-order}
We compare the fit under the perturbed model with the fit at the sparse reference, using the same convention for normalizing the columns of $M$ in both. The proof tracks where a small change in the moments could lead to a discrete change in the estimate. While the selected groups, loading lines, and rows remain aligned, the last regression gives a bound on coefficient error.

\paragraph{Span, grouping, and anchors.}
At the sparse reference, we assume positive lower bounds on $\sigma_d(L_0T\Gamma)$, the eigenvalues of the IV covariance and projected residual covariance, and the norms of the nonzero columns of $\Theta$. Each quantity stays positive if its perturbation is less than half its lower bound. The initial IV partition is also stable if twice the largest change in a within- or between-group distance is smaller than the minimum distance between distinct total-effect lines.

To see why partition refinement preserves these groups, consider $J/n$, the objective obtained by scaling the weighted IV effects by $1/\sqrt n$. At the reference, the true partition fits each group with one line, whereas every incorrect partition has a larger residual. If twice the largest change in any partition's objective is smaller than this gap, no move improves on the true partition. Screening also compares transfers out of singleton groups. Let $b>0$ be the smallest reference increase in $J/n$ over all single-IV transfers from the true partition, including those from singletons. If each increase changes by less than $b/2$, the increase in $J$ exceeds $nb/2$. The standardized IV effect norms and the IV correlation spectrum bound every screening denominator locally by $D\sqrt n$. Thus $nb/2>D\sqrt n$ suffices to retain every IV. Uniformly in this neighborhood, each group direction mapped back to measurement space has error $O(s)$ about its perturbed normalized line.

Let the columns of $Q_0$ form an orthonormal basis for $\col(L_0)$, and define $a=\min_{i:q_i\ne 0}\sqrt{p/d}\,\|q_i\|_2$ with $q_i=Q_0^\top e_i$. Singular-subspace perturbation and $\|E T\Gamma\|_{\rm op}\le\sqrt{pd}\,\epsilon\|T\Gamma\|_{\rm op}$ give a constant $C_a$ bounding scaled anchor-norm perturbations by $C_a r$. With this perturbation bound, the two-sided row inequality in the corollary includes each nonzero reference anchor and excludes each zero one. At each such anchor the strict dual witness and tangent-space rank in Section~\ref{sec:theory} give a positive sharpness modulus $c_i$. We compare the two objectives by rescaling a reference feasible point at the perturbed anchor and reversing that rescaling for a perturbed optimizer. The anchor denominator stays bounded away from zero, and the optimizer has bounded norm because it costs no more than the feasible point. The excess reference objective is at most $K_i r$ for a constant determined by these bounds and the span gap. Sharpness bounds the displacement by $K_i r/c_i$. Unit normalization and a maximum over the finite anchor set give a constant $C_u$ for sign-aligned atom displacements. Thus $C_a,C_u$ precede any sample selection.

\paragraph{Seed order, clustering, and polish.}
Seed selection depends on the order of the unit candidates by $\ell_1$ norm. By the certificate in Section~\ref{sec:theory}, each candidate off the true loading lines lies in the span of true directions with smaller norms. Among these comparisons, let $m_1$ be the smallest positive cost gap. If any such comparisons occur, we assume $2\sqrt p C_u r<m_1$. The spanning directions therefore still precede the candidate after perturbation, although copies of a true line may exchange order. Up to signs, any trial matrix of at most $d$ unit candidates differs from its reference by at most $\sqrt d C_u r$ in operator norm. Thus a dependent trial stays below the seed cutoff $g_s$, while adding a new true line gives a smallest singular value of at least $k-\sqrt d C_u r$, where $k=\sigma_{\min}([t_1,\ldots,t_d])$. Induction in cost order gives one seed per true line before the fallback is needed.

Let $m_A,m_C,m_F,m_U$ respectively denote the first-assignment cosine gap, the center eigengap, the post-update cosine gap, and the within-cluster noncopy cost gap defined in Section~\ref{sec:theory}. With $v=C_u r$ and $P$ the number of nonzero anchors, sufficient inequalities are
\[
 4v<m_A,\qquad 4Pv<m_C,\qquad
 2(v+8Pv/m_C)<m_F,\qquad 2\sqrt p\,v<m_U .
\]
These bounds preserve the assignments and the selected loading line in each cluster. Indeed, each unit inner product changes by at most the sum of the two direction errors, each cluster's outer-product sum changes by at most $2Pv$, and its leading unit eigenvector changes by at most $8Pv/m_C$ up to sign.

For refinement, the relevant margin is the minimum distance to the row cutoff, $m_I=\min_{ij}\big||t_{ij}|-.1\|t_j\|_\infty\big|$. If $1.1v<m_I$, the same rows are selected as at the reference. We assume the smallest positive singular value of the reference basis restricted to these rows exceeds twice the aligned span perturbation plus the numerical gap tolerance. The restricted singular-vector bound in the theorem proof therefore bounds the refined unit-loading error by $C_p r$. The final basis passes the cutoff $g_b$ (equal to $\tau$ by default) whenever $g_b<k-\sqrt d C_p r$.

\paragraph{Conversion and refit.}
We first align the signs of the total-effect columns with the reference and scale each column to norm $\sqrt p$. The signs do not affect coefficient magnitudes or graph decisions. With $D$ denoting the perturbed diagonal normalization, the total-effect matrix and edge coefficients in these units are $N=(L_0+E)TD$ and $B^*=D^{-1}BD$. We assume $M_0$ and $(M_0)_{Z_j^0,-j}$ have full column rank, where $Z_j^0$ contains the zero rows of reference loading $j$.

Full rank of $M_0$ and the preceding bounds on loadings and total effects give $O(r)$ perturbations in the normalized conversion matrix and pivot ratios. We assume these perturbations are below half the respective reference margins for the winning matching product and nonzero pivots, accounting for the numerical tolerances. This preserves the matching and bounds the preliminary coefficient error by $C_b r$. If the smallest reference signal exceeds the numerical cleanup tolerance by more than its perturbation bound (including the change in $D$), every true child remains in the preliminary regression. Setting an estimated null coefficient to zero can only reduce its error.

Let $\gamma$ be the smallest nonzero magnitude of the reference normalized direct loadings. The estimated implied loading matrix $\widehat M(I-\widehat B_{\rm raw})$ differs from the normalized reference by at most $C_z r$ for a design constant, by multiplication. Thus the refit selects precisely the reference zero rows if its tolerance $h_z$ (including the $10^{-7}$ slack) satisfies
\[
 C_zr<h_z<\gamma-C_zr.
\]
On these rows, we assume the operator-norm perturbation of the refit design is less than half the smallest singular value of the normalized reference matrix $(M_0)_{Z_j^0,-j}$. This bound keeps the least-squares fit well conditioned for every subset of its columns. For the fitted children $S$ and $b=(B^*)_{S,j}$, the identity $N(I-B^*)=(L_0+E)D$ yields
\[
 \|\widehat b-b\|_\infty\le
 \frac{\sqrt{|Z_j^0|}}{\sigma_{\min}(\widehat M_{Z_j^0,S})}
 \bigl[|D_{jj}|\epsilon+(1+\|b\|_1)\|\widehat M-N\|_{\max}\bigr] .
\]
Empty predictor sets have zero error under child inclusion. Taking the maximum proves the coefficient bound. Each strict superlevel set at $t\ge Cr$ is a subgraph of the true DAG, which proves the cutoff statement. In a shrinking neighborhood it suffices for $\epsilon+s$ to be of smaller order than the shrinking row and seed guards and the refit tolerance, with positive upper margins retained. The fixed-$\epsilon$ result requires the finite inequalities at the chosen guards.

\section{Support search and least absolute deviations}\label{app:small}
For small $d$, one can work directly with the support objective in Theorem~\ref{thm:id}. For each candidate order and each allowed set of children, regress $m_j$ on the total-effect columns of the candidate children of $j$ to maximize the number of zero residual rows. With exact directions an optimal set of consistent zero-row equations can be extended to full predictor rank, preserving those zeros. Enumerating independent row subsets therefore suffices; enumerating predictor subsets also covers solutions with zero coefficients. Combine compatible columns in the order, minimize total loading support, and break ties by edge count. Our population implementation treats residual magnitudes below $10^{-7}$ as numerical zeros. This search requires combinatorial work even when the LP certificate fails.

To see where support search and the anchored programs can differ, take loading rows $(0,3),\allowbreak(0,6),\allowbreak(3,0),\allowbreak(5,0),\allowbreak(6,1),\allowbreak(3,2)$. Each column has four nonzeros. A two-column mixture has at least five since the last two rows cancel at distinct ratios. For the second true column the six absolute entries divided by its $\ell_1$ norm are $(3,6,0,0,1,2)/12$. The line cancelling row 5 has larger normalized entries at rows 1 and 2; the first loading has larger entries at rows 3--6, including $3/17>2/12$ at row 6. A larger normalized entry gives a smaller objective at that anchor. The second column therefore never wins. With exact directions for the empty graph and for each orientation of an edge of magnitude .6, exhaustive search recovers all three graphs. IV-CRL recovers the two one-edge graphs and misses the basis in all three.

Independent LAD fits $m_j$ on $M_{-j}$ by minimizing the sum of absolute residuals and then uses the same zero-row coefficient refit. It can fail when a few large direct loadings dominate many small entries, because (S) counts nonzeros. Independent regressions can also select a cycle. Acyclic LAD restricts eligible predictors in each regression to children allowed by a common ordering, and minimizes the joint LAD loss over orderings. It provides a small-model alternative, with a different population objective from support search. The LAD row in Table~\ref{tab:sweep} uses independent regressions.

For Figure~\ref{fig:identification}, a two-column mixture has six rows with a single participating term, plus three with distinct cancellation ratios. At most one of the latter cancels. For three participating columns, at most one row of each support pattern cancels. Cancellation in all three patterns would require $v_1+av_2=v_1+bv_3=v_2+cv_3=0$ with positive $a,b,c$, implying $(ac+b)v_3=0$. At most two rows therefore cancel. The three rows with $a=1$ also certify full rank.

\section{Estimator implementation and synthetic experiments}\label{app:ablate}
\subsection{Implementation of Algorithm~\ref{alg:primary}}\label{app:est-implementation}

\paragraph{Step~\ref{step:regression}. Estimating and weighting IV effects.}
We use $n>K+d$ observations, a full-rank, column-centered IV design matrix $W$, and $2\le d\le\min(K,p)$. Fit the multivariate regression with an intercept and collect its IV coefficients as columns of $\widehat\Theta\in\R^{p\times K}$. Let $\widehat Q$ contain its leading $d$ left singular vectors and set $A=\widehat Q^\top\widehat\Theta$. Write $H=(W^\top W)^{-1}$ and let $CC^\top$ be the sample covariance of the projected regression residuals, with divisor $n-K-1$. We use the weighted columns $y_k=Y_{:k}=C^{-1}A_{:k}/\sqrt{H_{kk}}$. The first factor standardizes the projected coordinates for residual variation. The second gives each squared distance weight $1/H_{kk}$, so less precise IV effects receive less weight. With correlated IVs, the off-diagonal entries of $H$ describe dependence between coefficient estimates and enter the reassignment screen below.

\paragraph{Step~\ref{step:group}. Grouping IVs by target.}
We initialize $d$ groups by single linkage on the unit-normalized columns of $A$, using distance $(2-2|u^\top v|)^{1/2}$ for two unit columns $u,v$. To evaluate a proposed group $G$ in \eqref{eq:repair}, write $Y_G$ for the matrix with columns $y_k$, $k\in G$. For a fixed unit direction $u$, the least-squares strength is $a_k=u^\top y_k$. The squared distance from $y_k$ to the line is therefore $\|y_k\|_2^2-(u^\top y_k)^2$. Summing and optimizing over $u$ gives
\begin{equation}
 \min_{\|u\|_2=1,\, (a_k)_{k\in G}}\sum_{k\in G}\|y_k-a_k u\|_2^2
 =\|Y_G\|_F^2-\max_{\|u\|_2=1}u^\top Y_GY_G^\top u
 =\|Y_G\|_F^2-\sigma_1(Y_G)^2 .
 \tag{E.1}\label{eq:group-line}
\end{equation}
Here $\sigma_1(Y_G)$ is the largest singular value of $Y_G$. Its square is the largest eigenvalue of $Y_GY_G^\top$, attained in the maximization at a leading left singular vector of $Y_G$. Thus $\sigma_1(Y_G)^2$ is the sum of squared projections onto the best-fitting line. The remaining squared singular values sum to the residual and vanish when the columns are proportional.

At each iteration we choose the largest decrease in $J$ among repartitions of two groups and moves that merge two groups while splitting a third. For unions of at most ten columns we examine every bipartition. For larger unions we consider single transfers and swaps, and for a larger third group we consider singleton splits. We stop when the gain is at most $10^{-12}\max(1,\|Y\|_F^2)$.

\paragraph{Step~\ref{step:screen}. Screening IVs and estimating $M$.}
For each IV we evaluate the increase in $J$ from transferring it to each competing group, allowing a singleton source group to become empty. Let $\Delta$ be the change in the two groups' rank-one residual matrices in the original IV order and $R$ the corresponding correlation submatrix of $H$. We standardize each increase by dividing it by $\max\{1,2\sqrt{\operatorname{tr}(\Delta R\Delta^\top)}\}$. After comparing each IV with every competing group, we simultaneously drop all IVs whose smallest standardized increase is at most one. If a group loses every IV, its target is unresolved and we abstain. Otherwise, for each group we take a leading left singular vector $u$ of its retained weighted columns and map it back to measurement space as $\widehat QCu$. We scale this column of $\widehat M$ to length $\sqrt p$ and orient its largest absolute entry to be positive.

The difficulty distinguishing variants that target working memory from those that target comprehension in Example~\ref{ex:two-latents} can arise for any parent $g$ and child $h$. Write $m_g=B_{hg}m_h+r_g$, where $r_g$ contains the direct loading of $g$ and contributions from its other children. The sine of the angle between their total-effect lines is $\|(I-P_{m_h})r_g\|_2/\|m_g\|_2$, where $P_{m_h}$ projects onto the child's line. Only the component perpendicular to that line separates the two targets.

\paragraph{Step~\ref{step:anchors}. Generating candidate loadings.}
At anchor $i$, a line spanned by $x$ with $x_i\ne 0$ has a unique representative with entry one, namely $x/x_i$. Its objective in \eqref{eq:lp} is $\|x\|_1/|x_i|$, independent of the scale of $x$. Changing the anchor can therefore change which line minimizes the objective. For measurement $i$, write $q_i=\widehat Q^\top e_i$. We solve \eqref{eq:lp} only if $\sqrt{p/d}\,\|q_i\|_2>\tau$, to avoid fixing an entry on a nearly vanishing row of $\widehat Q$. We normalize each candidate $\widehat Qv$ to unit Euclidean length before comparing $\ell_1$ norms. We abstain if fewer than $d$ candidates are available or if the pool of programs is incomplete. The default time limits are one second per program and 30 seconds per pool.

For an exact solve the objective gap in Theorem~\ref{thm:est} is zero. For an approximate solve, let $P_i$ be the objective of a feasible candidate at anchor $i$ and $D_i$ the objective of any feasible dual solution. If the computed vector $x\in\col(\widehat Q)$ has $x_i\ne0$, use $x/x_i$ to satisfy the anchor constraint before evaluating $P_i$. By weak duality, the sample minimum $P_i^\star$ satisfies $0\le P_i-P_i^\star\le P_i-D_i$. Thus verifying $P_i-D_i\le C/\sqrt n$ at every eligible anchor, for a constant $C$ independent of $n$, suffices. The implementation uses fixed numerical tolerances and a time limit. These settings alone do not certify a gap that shrinks with $n$.

\paragraph{Step~\ref{step:cluster}. Clustering candidate loadings.}
To initialize the centers, we consider unit candidates in increasing $\ell_1$ order, breaking exact ties by anchor measurement index. We accept a candidate as a seed if the selected unit columns, including the candidate, have smallest singular value above $\tau$. If fewer than $d$ seeds pass, we fill the remaining places one at a time with the candidate least aligned with its nearest seed. With these initial centers in place, we assign each candidate to the center with largest absolute cosine and update each center to a leading eigenvector of the sum of its members' outer products. We repeat until assignments stabilize and abstain if a cluster is empty or assignments fail to stabilize in 100 iterations.

\paragraph{Step~\ref{step:polish}. Refining the direct loadings.}
Let $u$ be the unit member of smallest $\ell_1$ norm in a cluster and let $I(u)=\{i: |u_i|\le .1\|u\|_\infty\}$. We minimize $\|\widehat Q_{I(u),:}v\|_2^2$ over unit $v$. A right singular vector for the smallest singular value of $\widehat Q_{I(u),:}$ solves this problem. We require at least $d-1$ selected measurements and a gap exceeding $10^{-8}$ between the two smallest singular values, including an implicit zero for a $(d-1)$-row matrix. This gap measures how well the selected measurements determine one direction. The matrix of refined unit columns $\widehat Qv$ must have smallest singular value above $\tau$. We scale each column to length $\sqrt p$ to obtain $\widehat L$.

\paragraph{Step~\ref{step:match}. Matching loadings and refitting coefficients.}
We compute $C_0=\widehat M^\dagger\widehat L$ and match its columns to diagonal positions by maximizing the product of the absolute pivots. Each pivot's absolute value divided by the largest absolute entry in its column must exceed $10^{-10}$. We normalize each matched column by its signed pivot and subtract the resulting matrix from the identity. We set the diagonal of $B_{\rm raw}$ and entries of magnitude at most $10^{-8}$ to zero.

For latent variable $j$, take candidate children $\mathcal K_j=\{k:(B_{\rm raw})_{kj}\ne0\}$ and measurements $\mathcal I_j=\{i:|[\widehat M(I-B_{\rm raw})]_{ij}|\le\tau+10^{-7}\}$. On rows where the direct loading is zero, the identity $\ell_j=m_j-\sum_{k\in\ch(j)}B_{kj}m_k$ expresses the parent's total effects as a linear combination of its children's total effects. The preliminary conversion uses all measurements to express the estimated loading in the total-effect basis. The refit uses the zero-loading equations on $\mathcal I_j$ to choose slopes that minimize $\|\widehat M_{\mathcal I_j,j}-\widehat M_{\mathcal I_j,\mathcal K_j}\beta\|_2^2$. Thus we regress $\widehat M_{\mathcal I_j,j}$ on $\widehat M_{\mathcal I_j,\mathcal K_j}$ without an intercept. We keep the preliminary column if the regression lacks full rank. Otherwise its slopes replace the preliminary coefficients on $\mathcal K_j$, giving column $j$ of $\widehat B$.

\paragraph{Step~\ref{step:dag}. Ranking edges and selecting a DAG.}
We rank the $d(d-1)$ directed pairs by decreasing coefficient magnitude in the units set by the normalized $\widehat M$. Changing the relative latent units can change this ranking. For the edge cutoff, the proof of Theorem~\ref{thm:est} only needs $\tau_n\to0$ and $\sqrt n\,\tau_n\to\infty$. The first condition eventually places the cutoff below any fixed nonzero coefficient magnitude. The second makes the $O_p(n^{-1/2})$ estimation error negligible relative to the cutoff. Any $\tau_n=n^{-\alpha}$ with $0<\alpha<1/2$ satisfies both conditions. We use $\alpha=1/4$ as a default and vary it in Appendix~\ref{app:sens}. Let $t_{\rm DAG}$ be the smallest nonnegative cutoff for which edges strictly above the cutoff in magnitude form an acyclic graph. We report the DAG at $t=\max\{\tau,t_{\rm DAG}\}$ and the ratio $t/\tau$. A ratio above one indicates that a cycle raised the cutoff, which can also remove edges outside the cycle.

\subsection{Synthetic designs and additional results}\label{app:synthetic-results}
For Table~\ref{tab:sweep}, we drew ordered edges with probability .3, capped the number of children at three, and permuted labels. Independent loading supports have ten rows sampled without replacement per column, and nonzeros have random signs and magnitudes uniform on $[.5,1.5]$. Each latent variable receives two Gaussian IVs of strength $.7/\sqrt2$ in random IV order. Measurement noise variance is the average population signal variance divided by five. We generated the largest sample first and took prefixes for the smaller sizes. After fitting, we align estimated and true groups by their IV overlap. AP pools magnitude ties at each distinct threshold.

\paragraph{Errors in the selected graphs.}
After aligning latent labels, we computed SHD as the number of edge additions, deletions, and reversals needed to recover the true DAG, counting a reversal as one edit. For directed recall and FDP, a reversal misses one true arrow and introduces one false arrow. We assigned zero FDP to a returned graph with no edges. Table~\ref{tab:ablation-graph-metrics} averages each metric over the graphs returned by that method. At $n=16{,}000$, the cluster average returned all 15 graphs and achieved pooled AP .992, but its selected graphs averaged 4.53 edits. Mean recall was 90.3\% and mean FDP was 1.6\%.

\begin{table}[htbp]\centering\small
\caption{Directed graph recovery at the default cutoff on the twenty-node designs in Table~\ref{tab:sweep}. Fits gives the number of returned graphs out of 15. Structural Hamming distance (SHD), recall (TPR, \%), and false discovery proportion (FDP, \%) are averaged over those fits.}\label{tab:ablation-graph-metrics}
\setlength{\tabcolsep}{3pt}
\begin{tabular}{@{}lrrrr@{\quad}rrrr@{\quad}rrrr@{}}\toprule
 & \multicolumn{4}{c}{$n=1{,}000$} & \multicolumn{4}{c}{$n=4{,}000$} & \multicolumn{4}{c}{$n=16{,}000$}\\
\cmidrule(lr){2-5}\cmidrule(lr){6-9}\cmidrule(l){10-13}
Method & Fits & SHD & TPR & FDP & Fits & SHD & TPR & FDP & Fits & SHD & TPR & FDP\\\midrule
IV-CRL & 15 & 2.20 & 97.3 & 2.6 & 15 & 0.07 & 100.0 & 0.2 & 15 & 0.00 & 100.0 & 0.0\\
Without loading polish & 15 & 2.60 & 95.9 & 2.3 & 15 & 0.00 & 100.0 & 0.0 & 15 & 0.00 & 100.0 & 0.0\\
Cluster average & 15 & 6.67 & 87.2 & 3.6 & 15 & 2.60 & 95.3 & 1.7 & 15 & 4.53 & 90.3 & 1.6\\
Without partition repair & 12 & 8.50 & 85.4 & 10.5 & 15 & 0.07 & 100.0 & 0.2 & 15 & 0.00 & 100.0 & 0.0\\
Greedy $\ell_1$ & 14 & 5.00 & 95.1 & 6.9 & 15 & 0.20 & 100.0 & 0.5 & 15 & 0.00 & 100.0 & 0.0\\
Greedy support count & 8 & 32.38 & 50.7 & 43.7 & 14 & 21.43 & 68.4 & 27.5 & 15 & 8.53 & 88.1 & 12.4\\
Independent LAD & 15 & 10.60 & 74.3 & 4.0 & 15 & 7.00 & 83.0 & 0.4 & 15 & 11.67 & 71.8 & 1.6\\
\bottomrule\end{tabular}\end{table}

\paragraph{Additional ranking results.}
At $n=1{,}000$ in Table~\ref{tab:sweep}, mean within-graph AP on returned fits was .988 for IV-CRL, .917 for greedy $\ell_1$, .523 for support counting, and .976 for LAD. At $n=4{,}000$ the pooled AP for greedy $\ell_1$ was .99997 before rounding. In the fifty-node experiment with 500 measurements, 100 IVs, and a 240-second pool budget, the nine returned fits at $n=4{,}000$ gave AP .994. Counting all twelve attempts gave .742.

\paragraph{Which designs satisfy the assumptions?}
For a set $A$ of loading columns, let $N(A)$ be the union of their row supports and let $s_{\max}$ be the largest individual support size. Expansion requires $|N(A)|\ge s_{\max}+|A|$ for every $|A|\ge2$. Under the genericity condition of \citet{anandkumar2013learning}, a mixture supported on $A$ can cancel on at most $|A|-1$ of these rows. It therefore has at least $s_{\max}+1$ nonzeros. The independently drawn continuous nonzeros in the random sparse design give this genericity almost surely conditional on the support. On the 15 structures of Table~\ref{tab:sweep} we enumerated all $2^{20}-21$ subsets of size at least two per structure. The minimum of $|N(A)|-|A|-s_{\max}$ over all structures and subsets was five.

\begin{table}[htbp]\centering\small
\caption{Population loading checks by design. Each denominator counts distinct loading matrices. Anchor coverage requires a certified anchor for every true loading. The full loading check additionally tests all anchors, the seed-order and cluster margins, and the pure zero-row screens and their ranks.}\label{tab:cert}
\begin{tabular}{@{}lcc@{}}\toprule
Loading design & Anchor coverage & Full loading check\\\midrule
Random sparse, $d=5$ &15/15&14/15\\
Random sparse, $d=10$ &15/15&15/15\\
Twenty-node sweep (Table~\ref{tab:sweep}) &15/15&15/15\\
Earlier twenty-node sweep &15/15&13/15\\
Strong effects, unequal strengths, and singletons, $d=20$ &12/12&12/12\\
Random sparse, $d=50$ &12/12&12/12\\
Paired rows with no pure measurements, $d=5$ &15/15&8/15\\
Four donor panels, exactly sparse &4/4&4/4\\
Four-node CD4, intermediate and high leakage &0/2&0/2\\\bottomrule
\end{tabular}
\end{table}
The dual slack threshold was $10^{-5}$ and the rank and comparison tolerance was $10^{-7}$ in the loading certificate checks. For Table~\ref{tab:sweep} we also checked the graph-dependent conditions in Theorem~\ref{thm:est}. Across the 15 normalized designs the smallest restricted refit singular value exceeded 3.52, the smallest relative pivot was one, and the smallest nonzero coefficient and direct loading exceeded .160 and 1.09, respectively. Table~\ref{tab:cert} counts loading properties alone; these do not establish IV validity or guarantee recovery on a particular sample.

\paragraph{Recovery without pure measurements.}
We generated 15 designs with five latent variables and 50 measurements. Each measurement loaded on two latent variables, and each latent variable had 20 nonzero loadings. All 15 designs passed the anchor-coverage check in Table~\ref{tab:cert}. Eight passed the full loading certificate, and the other seven failed the cosine-margin check after the cluster centers were updated. For each design, we generated one dataset of 16,000 observations and fitted the estimator to its first 1,000, 4,000, and 16,000 observations. The estimated directed edge set matched the true edge set in all 15 designs at each sample size.

\begin{figure}[htbp]\centering
\includegraphics[width=.85\linewidth]{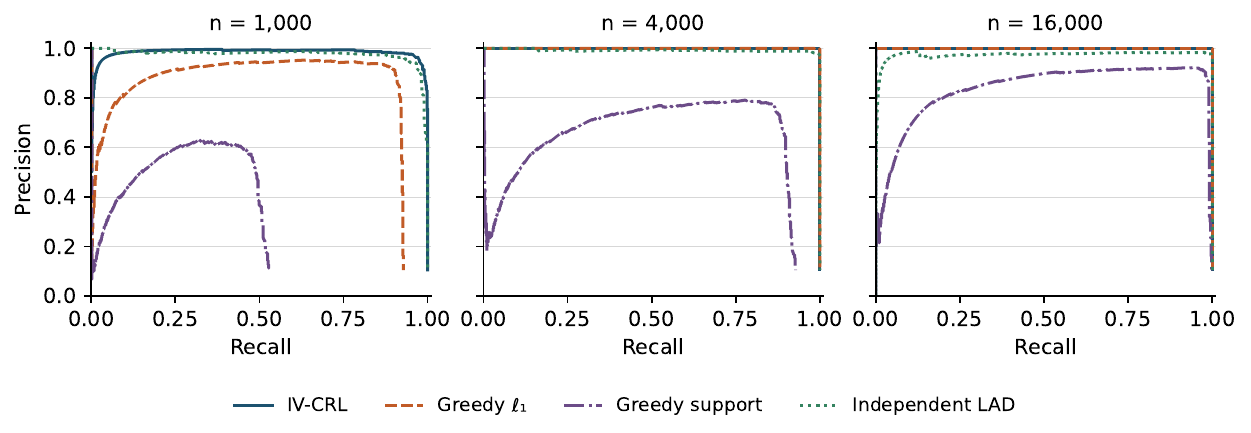}
\caption{Threshold sweeps on the same 15 twenty-node structures. An abstention contributes its true edges to the recall denominator. Curves end at the maximum recall attainable from returned fits, and coincident segments overlap.}\label{fig:pr}
\end{figure}
\paragraph{Repair comparisons.}
On the twenty-node panel of Table~\ref{tab:sweep}, omitting the final coefficient regression gave 2, 14, and 15 exact graphs at the three sample sizes. Disabling partition repair alone gave 12, 15, and 15 returned graphs, of which 3, 14, and 15 were exact. At $n=1{,}000$, repair gained one exact graph. In the strong-edge fifty-node setting at $n=1{,}000$, weighted and unweighted repair recovered twelve and six partitions, respectively. When strong edges, unequal IV strengths, and singleton groups occurred together, the reassignment screen flagged all twelve wrong partitions, although some retained assignments were still wrong.

\paragraph{Loading versus coefficient error.}
Plain-member loading RMSE at the three sizes was .1925, .0914, and .0453; polishing gave .1890, .0879, and .0437. Normalize the loadings to length $\sqrt p$ and align their signs before averaging each fit's RMSE. Coefficient RMSE over ordered pairs changed from .06552, .03117, and .01552 to .06564, .03079, and .01547. None of the selected masks contained a true nonzero across 900 column fits.

The combined cutoff exceeded its noise floor on 10/15, 1/15, and 0/15 IV-CRL fits. The median inflation ratios were 1.13, 1, and 1, and the maxima were 1.44, 1.06, and 1. The noise floor alone gave 1, 14, and 15 exact graphs, while the acyclic cutoff alone gave 3, 8, and 6. Neither component uniformly improves exact recovery on these data.

\paragraph{Matched covariance benchmark.}
We generated 20 four-node graphs with a random ordering, edge probability .4, one guaranteed edge of magnitude .55, and other magnitudes uniform on $[.4,.85]$. Each latent variable had two independent Gaussian IVs with random signed coefficients of magnitude .65. Each subject supplied three views of the same latent draw. Every view used the same row-permuted matrix consisting of $I_4$ stacked over $.8I_4$ and independent measurement noise with standard deviation .4. Under independent centered exponential disturbances the effective innovations after marginalizing IVs remain independent, with variance $1+2(.65)^2$ and third moment two. Both estimators recovered all twenty graphs on population moments in this arm.

For the paired correlated arm, let $\varepsilon_{ij}=U_i+V_{ij}-1$, with all common and private variables independent gamma draws of shape $1/2$ and unit scale. Each disturbance retains the centered exponential law and variance one. For $j\ne k$, $\Cov(\varepsilon_{ij},\varepsilon_{ik})=.5$. After adding the independent IV contributions the effective innovation correlation seen by the observational estimator is $.5/[1+2(.65)^2]\simeq .271$. Measurements, IVs, and graph rule follow the same protocol in both arms. Reused observation-level draws are the IVs and measurement noise; the disturbances are independently drawn for each arm.

TMLearn receives the view correspondences. We symmetrize centered second and third cross-view moments over all six permutations, whiten the rank-four second moment, and use orthogonal power iteration on the third moment (200-update cap, squared angular tolerance $10^{-12}$). For the observational sparse basis, solve the coordinate LPs in row order and keep independent columns. Both methods use the same normalization, pivot matching, and threshold rule. For evaluation we align TMLearn by its loadings and IV-CRL by its target assignments. In the independent arm a single spectral contraction instead of power iteration recovered 8/20 and 11/20 graphs. Adding a zero-row coefficient refit to the power version left both exact counts unchanged.

\subsection{Gaussian chain benchmark with observational methods}\label{app:chain-benchmark}
The graph was $Z_1\to Z_2\to Z_3$ in every replicate. Each latent variable had four distinct pure indicators and two independent standard Gaussian IVs. Independent random signs and uniform magnitudes on $[.3,.7]$ and $[.5,1.5]$ determined the edge coefficients and nonzero loadings, respectively. Each IV coefficient had magnitude $g/\sqrt{2}$, where $g$ denotes IV strength. Structural and measurement errors were independent Gaussian and independent of the IVs. Structural errors had unit variance, and the measurement noise variance was one fifth of the mean measurement signal variance. Marginalizing the IVs leaves independent Gaussian inputs to the three latent equations. At a fixed graph and loading matrix, varying $g$ thus preserves the standardized population distribution of the measurements while changing the information in the IVs. We used 100 replicate seeds, reusing each seed and its coefficients at both sample sizes and both IV strengths.

IV-CRL used its default graph cutoff. RLCD used the public \texttt{causal-learn} implementation (0.1.4.8) with its defaults. In Tetrad 7.6.4, FOFC used standardized measurements, Wishart tetrad tests at level .01, and GAP clustering. MIMBuild used the estimated clusters, minimum cluster size three, and SEM-BIC penalty two. For scoring only, we matched estimated to true latent nodes by minimizing disagreements in measurement adjacency, padding with empty columns for missing or extra nodes. For IV-CRL we represented each fitted loading by its four largest entries in absolute value for this matching. Exact skeleton recovery required the correct undirected edge set after matching. For edge-level comparisons we computed recall and false discovery proportion within each dataset and then averaged, assigning zero false discovery proportion to an empty estimate.

Skeleton SHD counts missing and extra undirected edges after the same matching.

\begin{table}[htbp]\centering\small
\caption{Gaussian chain skeleton recovery. Returned and exact counts use all 100 attempts per method and setting. Mean SHD, recall, and FDP use the same datasets across methods within each setting (common fits).}\label{tab:chain-benchmark}
\begin{tabular}{@{}rrlrrrrrr@{}}\toprule
$n$ & $g$ & Method & Returned & Exact & Common fits & Mean SHD & Recall (\%) & FDP (\%)\\\midrule
500 & 0.3 & IV-CRL & 94 & 64 & 93 & 0.40 & 90.3 & 8.2\\
 &  & FOFC/MIMBuild & 99 & 62 &  & 0.51 & 74.7 & 0.0\\
 &  & RLCD & 100 & 0 &  & 1.85 & 8.6 & 1.1\\
\addlinespace 500 & 0.7 & IV-CRL & 100 & 99 & 100 & 0.01 & 99.5 & 0.0\\
 &  & FOFC/MIMBuild & 100 & 63 &  & 0.51 & 74.5 & 0.0\\
 &  & RLCD & 100 & 0 &  & 1.90 & 6.0 & 1.0\\
\addlinespace 1,000 & 0.3 & IV-CRL & 100 & 89 & 100 & 0.14 & 97.5 & 3.5\\
 &  & FOFC/MIMBuild & 100 & 70 &  & 0.43 & 79.0 & 1.0\\
 &  & RLCD & 100 & 15 &  & 1.40 & 30.0 & 0.0\\
\addlinespace 1,000 & 0.7 & IV-CRL & 100 & 100 & 100 & 0.00 & 100.0 & 0.0\\
 &  & FOFC/MIMBuild & 100 & 65 &  & 0.50 & 75.0 & 0.0\\
 &  & RLCD & 100 & 15 &  & 1.30 & 35.0 & 0.0\\
\bottomrule\end{tabular}\end{table}
IV-CRL returned 394 graphs in 400 attempts. In six datasets with $n=500$ and $g=.3$, screening left a latent target without a retained IV. MIMBuild reached its optimization limit on one other dataset in that setting. RLCD returned all 400 outputs. Across all attempts, IV-CRL recovered 352 skeletons exactly and recovered both the directed graph and the IV partition in 346 cases.

\subsection{One-at-a-time tuning sensitivity}\label{app:sens}
On the 15 twenty-node structures in Table~\ref{tab:sweep}, the default settings recovered 4, 14, and 15 exact DAGs at $n=1{,}000$, $4{,}000$, and $16{,}000$, respectively. Varying one setting at a time changed these counts for the three settings shown below. Each triple follows the same sample-size order.
\begin{center}\small\begin{tabular}{@{}lrrrrr@{}}\toprule
Setting & Default & Lower value & Exact DAGs & Higher value & Exact DAGs\\\midrule
Coefficient refit row multiplier & 1 & 0.5 & 2 / 15 / 15 & 2 & 3 / 14 / 15\\
Edge noise floor multiplier & 1 & 0.5 & 3 / 8 / 7 & 2 & 0 / 3 / 13\\
Exponent in edge noise floor & 0.25 & 0.2 & 1 / 9 / 15 & 0.3 & 3 / 8 / 11\\
\bottomrule\end{tabular}\end{center}

Across all 15 structures, varying the other screens, guards, numerical tolerances, and iteration and repair budgets gave the default exact counts at each sample size. In additional solver checks on the first five structures, tightening the dual LP feasibility tolerance from $10^{-9}$ to $10^{-10}$ left one anchor pool incomplete at $n=1{,}000$, reducing the exact count from one to zero.

\section{Donor panel construction}\label{app:donor}
Expression measurements are from the public OneK1K resource \citep{yazar2022single}, CELLxGENE version \nolinkurl{1e44db10-b572-46cc-adae-dcc7acd44ca6}. Release identifiers and source digests accompany the analysis code. The donor data supply expression loadings and joint residuals; the IVs and graphs are simulated.

For the CD4 panels the donor split was 480/480 for calibration and residual resampling. Four standardized proxies (TCF7, IL7R, LTB, and CCR7) defined the original coordinates. The eight-node extension added CD3D, CD3E, MAL, and IL32. The B-cell analysis (475/466 donors) used MS4A1, CD79A, CD74, and CD37; the monocyte analysis (267/273) used LST1, S100A8, FCGR3A, and CTSS. Each cell type used the common donor-ID split. We regressed each standardized eligible gene jointly on the proxies. To construct the panel, we selected four distinct genes with large partial coefficients for each proxy. For each pair of proxies we selected two additional distinct genes, ranking genes by the smaller of the two absolute coefficients. This gave 28 measurements in each four-node panel and 88 in the eight-node panel. The panel determines both the support mask and the unrestricted loadings before simulation. The calibration/residual separation preserves the pairing of proxy and measurement disturbances within each resampled donor. Each panel has 12 planted DAGs and three sample paths per graph. On the original four-node panel there are 1, 2, 3, and 2 IVs per target with strength $.8/\sqrt{|G|}$.

\section{A leakage family inside the certified neighborhood}\label{app:certified-family}

We construct a three-variable example in which two small off-support loadings introduce an apparent edge $1\to3$. At the sparse reference, the six measurements have loading matrix $L_0=(I_3,I_3)^\top$, and the only edge is $1\to2$, with $B_{21}=1/2$. The three independent standard Gaussian IVs target one variable each in permuted order. The latent disturbances are independent Gaussian variables with standard deviation .08, and there is no additional measurement error. The projected residual covariance is positive definite. Adding $E_{31}=\epsilon$ and $E_{61}=\epsilon/2$ changes the column space of $\Theta$ and gives a normalized population coefficient error of
\[
 e_{\rm pop}(\epsilon)=
 \frac{3\epsilon/4}{\sqrt{5/4+5\epsilon^2/8}}.
\]
Thus a strictly positive error persists with infinite data even though the selection remains inside the sufficient neighborhood.

To verify that this error occurs within the certified neighborhood, we check the population margins for $0\le\epsilon\le .01$. A vector in the perturbed loading space $\col(L_0+E)$ is
$(a,b,c+\epsilon a,a,b,c+\epsilon a/2)^\top$. For anchors 1 or 4, $a=1$, $b=0$, and every optimum has $-\epsilon\le c\le-\epsilon/2$. For the other four anchors the optimum remains the corresponding sparse reference column rescaled to anchor value one. At reference, each anchored objective grows linearly away from its optimizer. The unit atoms move by at most $v=\epsilon$. The tilted unit direction after orthogonalizing against the third line is proportional to $(1,0,\epsilon/4,1,0,-\epsilon/4)^\top$ and its angular displacement is at most $\epsilon/4$. Consequently the scaled row-norm perturbation is at most $\epsilon$, while the minimum positive reference row norm and basis singular value are both one. Even at $n=16{,}000$ the guard is .089, above $\sqrt{3}\epsilon$; all three tested guards also lie below $1-\sqrt{3}\epsilon$.

The smallest positive level, $.0005$, is also inside a seed and clustering neighborhood bounded uniformly over the direction of $E$ at population. For any $\|E\|_{\max}\le\epsilon$ and anchor $i$ of type $j$, the competitor $e_j/(1+E_{ij})$ and $\|(L_0+E)x\|_1\ge(2-6\epsilon)\|x\|_1$ give
\[
 \|x\|_1\le\frac{2+6\epsilon}{(1-\epsilon)(2-6\epsilon)}\le1+8\epsilon
\]
for any minimizing coefficient vector and $\epsilon\le .0005$. Feasibility gives $|x_j-1|\le\epsilon\|x\|_1$, hence $\|x-e_j\|_1\le 11\epsilon$. The Euclidean displacement before unit normalization is at most $\sqrt2\|x-e_j\|_1+\sqrt6\epsilon\|x\|_1$. Dividing by the reference norm and allowing a factor two for normalization bounds the unit-atom displacement by $26\epsilon$. Thus even the conservative value $v=.013$ clears the seed guard and both assignment tests below. The span sine bound $\sqrt{18}\epsilon/(\sqrt2-\sqrt{18}\epsilon)$ also leaves every anchor eligible.

There are six population atoms. The reference first- and second-assignment gaps are one and the center eigengap is two. There are no noncopy cost comparisons at reference. Substitution of $v=.01$, $P=6$, $m_C=2$ into the center-update inequalities of Corollary~\ref{cor:leak} gives $.04<1$, $.24<2$, and $.50<1$. The relative zero-screen boundary margin is $.1/\sqrt2>.011$ and its reference restricted singular gap is one. The polished first column has $b=0,c=-3\epsilon a/4$, since this minimizes the ratio of energy outside rows 1 and 4 to total energy. The other polished columns are unchanged. The three polished lines remain orthogonal. With one IV per slot the partition is unique; in projected residual units the weighted population IV effect vectors are orthogonal with equal norm $\sqrt n/.08$. A transfer into another singleton has standardized loss $\sqrt n/.16>1$. The whitened covariance is nonsingular throughout the interval.

In the polished loading basis the total-effect matrix $M$ is unit lower triangular before scaling, with outgoing coefficients $1/2$ and $3\epsilon/4$ for node 1. The diagonal matching remains unique. Expressed in normalized coordinates, the largest formerly zero entry of the implied direct loadings is at most $\sqrt3\epsilon/4$ and the changes in the nonzero magnitudes are of order $\epsilon^2$ (bounded by $\epsilon$ here). Every true nonzero magnitude exceeds one. Hence the frozen refit screen, between .089 and .178 at the sample sizes tested, selects exactly the reference zeros. On these rows, the total-effect columns for the two candidate children of node 1 occupy disjoint row pairs. The fit averages the two contaminated entries, giving $3\epsilon/4$ before normalization; the other columns retain their zero outgoing effects. Restricted designs for the other two nodes retain full rank by their identity rows. The diagonal pivot, raw-signal, and singular-value tolerances are all separated at reference. The positive perturbation levels in the experiment exceed numerical cleanup for the induced coefficient. These checks verify the deterministic conditions along this loading family; they make no claim that a random finite-sample perturbation on every dataset meets every sufficient inequality.

All 432 sample fits returned a ranking. At zero leakage the median error fell from .00396 to .00209 and .00102 at 1,000, 4,000, and 16,000 observations. At $\epsilon=.01$ the corresponding medians were .00744, .00658, and .00655; the population error was .00671. Figure~\ref{fig:verified-leakage} illustrates the sampling floor and its transition to fixed bias for this family. The corollary bounds error from above; other directions of perturbation can have smaller bias.

\end{document}